\documentclass{article}
\usepackage{arxiv}

\usepackage[utf8]{inputenc}
\usepackage[T1]{fontenc}
\usepackage{amsmath}
\usepackage{amsfonts}
\usepackage{booktabs}
\usepackage{graphicx}
\usepackage{subcaption}
\usepackage{comment}
\usepackage{xcolor}
\usepackage{tikz}
\usetikzlibrary{positioning,arrows.meta,fit,backgrounds}
\usepackage{microtype}
\usepackage[numbers,sort&compress]{natbib}
\usepackage{url}
\usepackage[hidelinks]{hyperref}

\hypersetup{
  pdftitle={Gamifying Language-Mediated Abstraction: Three Years of Word Ladders in the Wild},
  pdfauthor={Marianna Bolognesi, Andrea Ferrari, Tommaso Lamarra, Adele Loia, Laura Occhipinti, Giulia Rambelli, Andrea Amelio Ravelli, Paola Vernillo, Caterina Villani}
}

\newcommand{\Description}[1]{}

\title{Gamifying Language-Mediated Abstraction: Three Years of Word Ladders in the Wild}
\renewcommand{\shorttitle}{Three Years of Word Ladders in the Wild}

\usepackage{authblk}

\author[1]{Marianna Bolognesi\thanks{Corresponding author: \texttt{m.bolognesi@unibo.it}. The authors are current and former members and collaborators of the ABSTRACTION research group (PI: Marianna Bolognesi), \url{https://www.abstractionproject.eu}.}}
\author[2]{Andrea Ferrari}
\author[1]{Tommaso Lamarra}
\author[3]{Adele Loia}
\author[1]{Laura Occhipinti}
\author[4,5,6]{Giulia Rambelli}
\author[7]{Andrea Amelio Ravelli}
\author[1]{Paola Vernillo}
\author[8]{Caterina Villani}
\affil[1]{Department of Modern Languages, Literatures and Cultures, University of Bologna, Italy}
\affil[2]{IMA Group S.p.A., Italy}
\affil[3]{University School for Advanced Studies IUSS Pavia, Italy}
\affil[4]{Institute of Language, Communication and the Brain, Aix-Marseille Université, France}
\affil[5]{Laboratoire Parole et Langage (UMR 7309), CNRS, Aix-Marseille Université, France}
\affil[6]{Laboratoire d'Informatique et Systèmes (UMR 7020), CNRS, Aix-Marseille Université, France}
\affil[7]{Department of Sociology, University of Trento, Italy}
\affil[8]{Department of General and Applied Psychology, Faculty of Psychology and Educational Sciences, Ghent University, Belgium}

\date{}

\begin{document}
\maketitle
\begin{abstract}
Gamification promises to make linguistic data collection engaging, scalable and open to populations beyond university students. In the ERC project ABSTRACTION, we used it to collect data on \textit{language-mediated abstraction}, i.e., on how speakers move from a word to more general and more specific ones. Unlike expert taxonomies and rating norms, a game lets speakers produce categories themselves, in open vocabulary, repeatedly, and across ages and backgrounds. We present \textit{Word Ladders}, a free mobile game in which players build ladders of increasingly general words above a seed word and increasingly specific words below it, in Italian or English. We describe its game design, its crowd-validated scoring and its curation back-office, and report on more than three years in the wild, in a deployment that is now concluding. The game attracted 4,449 registered players, including many pupils, who produced 40,635 raw ladders with more than 38,000 unique word forms. For our purpose, however, the game proved a demanding method. Despite the classic game elements, many entries did not follow the task, sociodemographic self-reports were often unreliable, and automatic cleaning was not reliable enough, so curation had to be manual. Fortunately, we also relied on a classic method, Best-Worst Scaling, for our specificity norms. Rather than the main source of specificity metrics, Word Ladders became a methodological hub: the ladder task proved a fertile ground for connected studies, on paper with children in schools, in public engagement and with AI models. Since 2022, large language models (LLMs) have also changed the wisdom-of-the-crowd rationale for gamified data collection, as many tasks that once required many human contributors can now be performed by AI. We argue that gamification in 2026 is less a way of obtaining volume than a way of capturing how real people, in their variety, actually behave.
\end{abstract}

\keywords{Gamification \and Games with a purpose \and Linguistic data collection \and Crowdsourcing \and Semantic taxonomies \and Specificity \and Word Ladders}

\section{Introduction}
Gamification is increasingly used in the language sciences to turn repetitive data-collection tasks into activities that people choose to do \cite{von2008designing, jurgens2014s, madge2017testing, bonetti2021measuring, kim2023collecting}. Its promises are well known: more engaged participants, larger samples, repeated participation over time, and access to populations beyond the usual pool of university students. The evidence, however, is mixed \cite{lumsden2016gamification, gundry2019validity}, and many evaluations are laboratory pilots or short campaigns. Much less is known about what happens when a gamified linguistic task is released in the wild and played for years by the general public.

This paper is part of ABSTRACTION (\textit{Unlocking Meaning from Experience through Language}),\footnote{Grant agreement ERC-2021-STG-101039777.} a project funded by the European Research Council and led by Marianna Bolognesi at the University of Bologna. In ABSTRACTION, we used gamification for a specific scientific purpose: collecting data on \textit{language-mediated abstraction}, and in particular on how speakers move from a word to more general and more specific ones (Section~\ref{sec:motivation}). Existing resources on this categorical dimension of abstraction are of two kinds: expert taxonomies such as WordNet \cite{miller1995wordnet} encode what lexicographers know rather than what speakers know, while rating norms, such as the specificity norms collected with Best-Worst Scaling \cite{bolognesi2023specificity, specificity_en}, are reliable, but they rely on words pre-selected by experimenters, on metalinguistic judgements, and on short sessions with mostly adult participants. A game-based approach could complement these methods by addressing some of their limitations:  speakers produce the categories themselves, the vocabulary is open, people can play repeatedly, and the same task can reach children and adults of different backgrounds, together with information on who they are.

The resulting game, \textit{Word Ladders}, was released for free on the Android and iOS stores in September 2023\footnote{Google Play: \url{https://play.google.com/store/apps/details?id=it.synesthesia.abstraction}; App Store: \url{https://apps.apple.com/it/app/word-ladders/id6448751602}.}. A player receives a seed word and builds a ladder of increasingly general words above it and increasingly specific words below it: given \textit{apple}, for instance, \textit{fruit} and \textit{food} above, \textit{Granny Smith} below (Figure~\ref{fig:ladder}). Each ladder is thus a small slice of a speaker's taxonomy, built through the relation of \textit{categorical inclusion} (IS-A).\footnote{Throughout the paper, we call \textit{generalization} the production of more general words above the seed word, and \textit{specification} the production of more specific words below it. We reserve \textit{abstraction} for the broader phenomenon of language-mediated abstraction, of which both processes are part. Generalization in this sense should not be confused with the application of learned patterns to new cases \cite{ilievski2025aligning}.}  Our laboratory pilot with university students was encouraging: compared with an online form, the game yielded longer ladders of comparable quality, more motivated participants and better perceived usability \cite{genovese_gamification}. We released a technical description of the app as a preprint a few months after launch \cite{wordladders_arxiv}.

This paper reports what happened next, in the wild. When ABSTRACTION started, in 2022, we conceived the app as the main source of the data from which specificity metrics would be extracted. The game did reach a large and varied public: thousands of players, including many pupils, produced tens of thousands of ladders and a vocabulary far larger than any list of seed words. For our purpose, however, it proved a demanding method. Despite the classic game elements (points, levels, badges, leaderboards, challenges), many players played only a few games, many entries did not follow the task, and sociodemographic self-reports were often unreliable. Automatic cleaning did not prove reliable enough, so the ladders had to be curated manually \cite{occhipinti_underreview}, at a considerable cost. In parallel to the implementation of specificity metrics through this innovative gamified approach, we had planned a classic alternative, and we collected our specificity norms with Best-Worst Scaling \cite{bolognesi2023specificity, specificity_en}. As such, in hindsight, the game became a methodological reference point, a \textit{hub} for connected studies in which the idea of the ladder task proved fertile: on paper with children in schools \cite{villani2025cogsci, villani2026applied}, in public engagement activities, and with AI models \cite{puccetti2025wordnet, ravelli2024yet, ravelli_underreview, puccetti_underreview}.

ABSTRACTION started in the same year in which conversational LLMs were released to the public \cite{chatgpt2022}. Much of the rationale for gamified data collection rests on the \textit{wisdom of the crowd}: many human contributors are needed because they can do what external knowledge-based resources constructed by expert lexicographers cannot. Since 2022, many such tasks, including producing a plausible chain of hypernyms, can be performed fairly well by AI \cite{puccetti2025wordnet} despite some interesting differences with associations and categorizations produced by humans \cite{pedrotti2025humans}. We do not take this as the end of gamification in research, but as a change in its purpose. Together with a realistic account of what gamification can and cannot deliver for linguistic data collection, our present contributions are:
\begin{enumerate}
    \item the design of a game for collecting taxonomic word associations: its game elements (Section~\ref{sec:design}), its crowd-validated scoring (Section~\ref{sec:scoring}) and its curation back-office (Section~\ref{sec:architecture});
    \item an account of a deployment of more than three years in the wild, which is now concluding: who played, what they produced, and what curation it requires (Sections~\ref{sec:deployment} and~\ref{sec:curation});
    \item an overview of the connected studies for which the task served as a hub, on paper and with AI (Section~\ref{sec:adapt});
    \item lessons learned for researchers who use gamification in 2026 to collect linguistic data from diverse populations (Section~\ref{sec:discussion}).
\end{enumerate}

\begin{figure}[t]
    \centering
    \includegraphics[width=0.62\linewidth]{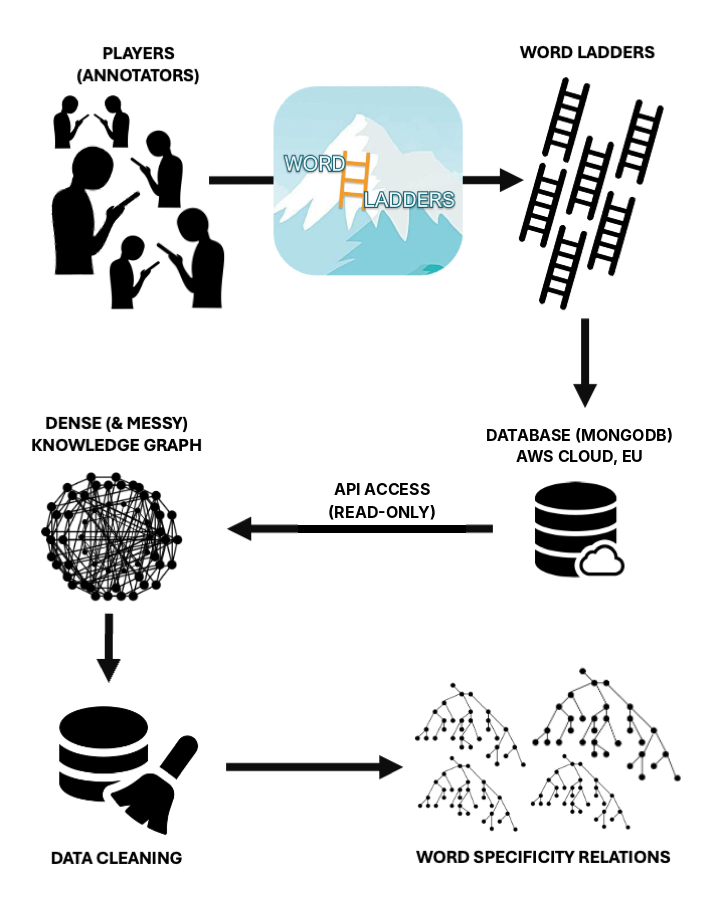}
    \caption{Workflow of data collection and processing. Ladders produced by players are stored under pseudonyms in the Database (MongoDB), hosted on a dedicated AWS instance in the European Union, and read through an authenticated, read-only research API. The resulting dense and noisy graph is curated in a research back-office (Section~\ref{sec:architecture}) and then used to derive word specificity relations and measures (Section~\ref{sec:curation}).}
    \Description{Workflow from mobile gameplay through cloud storage, API access, a dense noisy knowledge graph, data cleaning, and word specificity relations.}
    \label{fig:game_workflow}
\end{figure}

\section{Related Work}
\subsection{Gamification and games with a purpose}
Gamification is the use of game design elements in non-game contexts to stimulate participation \cite{deterding2011game}. In NLP, gamification has mostly taken the form of \textit{games with a purpose} (GWAPs), in which the players' moves produce annotations of scientific or practical value, such as semantic annotations or image labels \cite{von2008designing, jurgens2014s, madge2017testing}. GWAPs promise to scale up data collection that is otherwise boring for participants and costly for researchers \cite{mcpherson2007gs, deright2015just, long2023games}.

In the language sciences, gamification has been applied to second-language acquisition, grammar learning and the collection of linguistic data \cite{benini2021critical, dehghanzadeh2021using, shortt2023gamification, smith2022games, purgina2020wordbricks, eryiugit2023gamified, kim2023collecting, ogawa2020gamification}, and to the design of linguistic annotation games whose mechanics are orthogonal to the annotation task \cite{bonetti2021measuring}. Evidence for its benefits is, however, mixed \cite{lumsden2016gamification}. It depends on the population and the task \cite{smiderle2020impact, hammady2022serious, qian2016game}, and game elements may introduce uncontrolled variables \cite{gundry2019validity}. 

\subsection{Gamifying the elicitation of taxonomic relations}
The closest precedents to Word Ladders are games and online tasks that collect lexical-semantic relations from the public. JeuxDeMots, launched for French in 2007, asks pairs of players to produce terms related to a prompt and retains the associations on which players agree \cite{lafourcade2007making}; over the years it has grown into a large lexical network with typed relations, hypernymy included. The Small World of Words project collected free word associations online for over 12,000 English cue words, together with information on participants \cite{dedeyne2019small}. Word Ladders differs from both in two respects: it constrains responses to a single relation, categorical inclusion, and it asks players to chain that relation over several steps, in both directions, so that each response is an ordered path rather than a set of associates.

Linguistic data for NLP are hard to collect through a highly recreational game, because the information required from players demands substantial cognitive effort, which tends to discourage users looking for quick rewards. Word Ladders addresses this challenge by framing the effort itself as the benefit: the game offers vocabulary training and a sense of mastery, alongside the usual competitive and progression elements.

The laboratory pilot of Word Ladders \cite{genovese_gamification} also showed that game modes matter: among the game modes, the 1-vs-1 challenge produced the longest and most accurate ladders, and debriefing sessions informed the released version, for example the length of the timer (Section~\ref{sec:modes}).

Finally, as anticipated above, the Word Ladders task has been carried over to LLMs \cite{puccetti2025wordnet}, which have also been used to approximate human specificity ratings \cite{ravelli2024yet, ravelli_underreview} and category exemplars \cite{pedrotti2025humans}. We discuss these connected studies in Section~\ref{sec:adapt}.

\section{Theoretical Background: Language-Mediated Abstraction}
\label{sec:motivation}
Cognitive and computational work on abstraction often conflates two variables: \textbf{concreteness} (\textit{banana} vs.\ \textit{belief}) and \textbf{specificity} (\textit{banana} vs.\ \textit{food}). Abstract words are often assumed to also be general. Our work has shown that the two variables are only weakly to moderately correlated and should be treated as distinct dimensions of abstraction \cite{bolognesi2020abstraction, bolognesi2023specificity, specificity_en, villani2024semantic}. We have also argued that specificity is the missing piece in theories of embodied language comprehension \cite{bolognesi2025beyond}, and that the two dimensions together predict where cognitive delegation to language models should be strongest \cite{bolognesi2026abstraction}; metrics and norms are reviewed in \cite{villani2026specificity}. Specificity contributes to the contextual variability of nouns beyond concreteness, in both Italian and English \cite{rambelli2023contextual, rambelli2024contextual}. The two dimensions have additive effects in semantic categorization \cite{lamarra2026specificity} and drive different perceptions in children: concreteness affects how clear texts appear, specificity how informative \cite{occhipinti2026cogsci, occhipinti2026children}. Abstractness shapes conversational dynamics \cite{mazzuca2025abstractness}: abstract sentences elicit more uncertainty and curiosity than concrete ones \cite{mazzuca2024abstract}. Likewise, general sentences elicit more curiosity and more requests for clarification than specific ones \cite{lamarra_underreview}. In naturalistic interaction, speakers use more concrete and more specific nouns for novel objects than for known ones \cite{lamarra2025concrete}. Specificity also matters for the annotation of genericity in context \cite{collacciani2024specifying, puccetti2024abricot}.

Measuring specificity requires resources. WordNet \cite{miller1995wordnet} encodes the IS-A relation and allows taxonomic depth to be used as a proxy \cite{bolognesi2020abstraction}, but its expert vocabulary is far larger than any speaker's lexical knowledge, so depth-based scores do not reflect what speakers know. We therefore collected our main specificity norms from speakers for Italian \cite{bolognesi2023specificity} and English \cite{specificity_en} with Best-Worst Scaling \cite{louviere2015best}, in which participants indicate the most and the least specific word in tuples of four. These norms are reliable, but they cover only words pre-selected by experimenters and do not show which categories speakers themselves produce.

Word Ladders complements the norms with a \textit{generative} task that targets language-mediated abstraction directly: players produce the categories themselves. The data reveal which hypernyms and hyponyms speakers actually retrieve, how many taxonomic levels they can traverse, and how this varies across speakers and over development \cite{villani2026applied}. Because the task is open, it can also surface social stereotypes: during a public engagement event, some players spontaneously placed \textit{man} above \textit{doctor} and \textit{woman} above \textit{caregiver} (an informal observation, not a systematic analysis).

\section{Game Design}
\label{sec:design}
\subsection{Core task and rules}
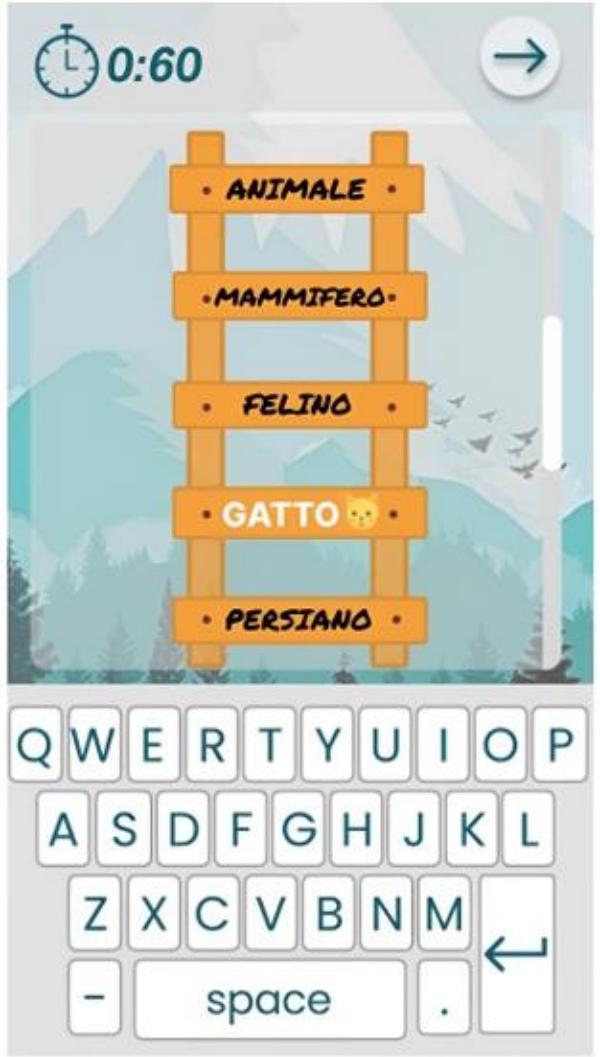
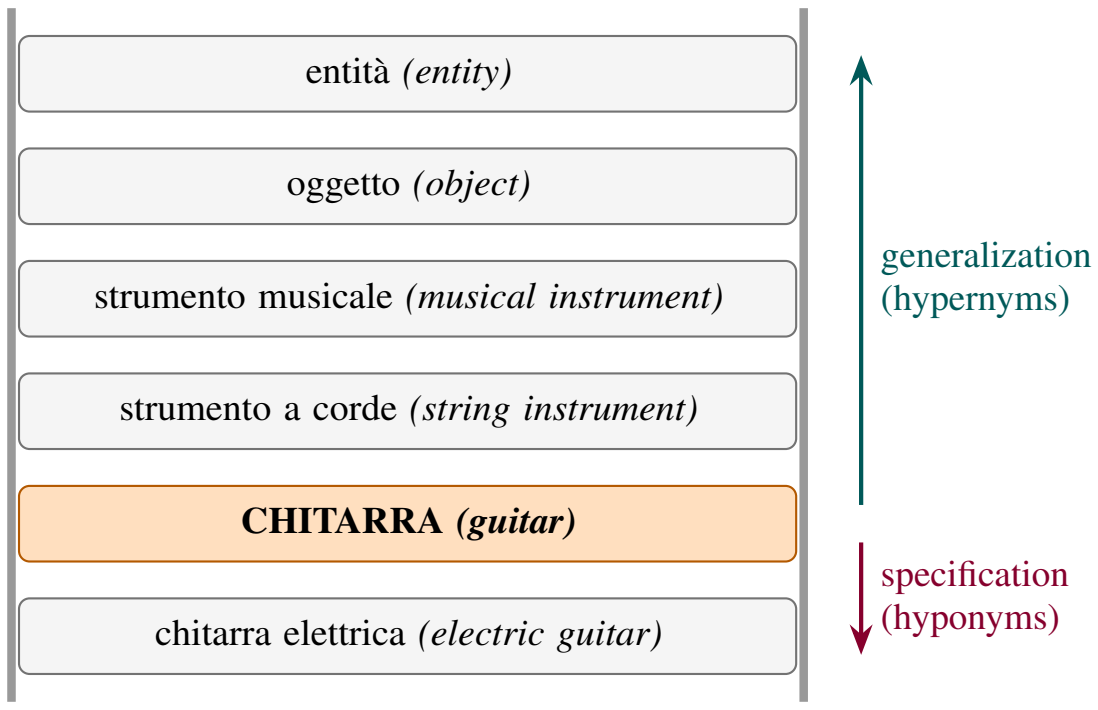
\begin{figure}[t]
\centering
\begin{subfigure}[b]{0.3\linewidth}
  \centering
  \includegraphics[width=0.8\linewidth]{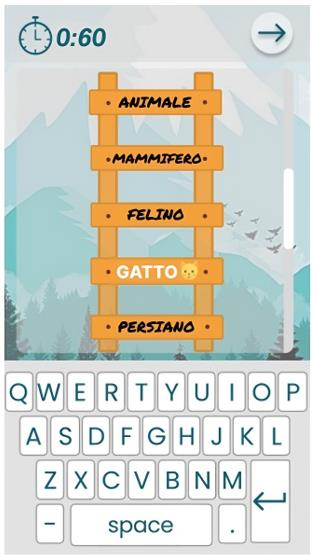}
  \caption{The app (Italian interface).}
  \label{fig:ladder_app}
\end{subfigure}\hfill
\begin{subfigure}[b]{0.66\linewidth}
  \centering
  \begin{tikzpicture}[x=1cm,y=0.62cm,
    rung/.style={draw=black!55, fill=black!4, rounded corners=2pt, text width=5.0cm, inner xsep=2pt, minimum height=0.5cm, font=\scriptsize, align=center},
    seed/.style={rung, fill=orange!25, draw=orange!70!black, font=\scriptsize\bfseries}]
    \draw[black!40, line width=1.6pt] (-2.62,0.7) -- (-2.62,-6.7);
    \draw[black!40, line width=1.6pt] (2.62,0.7) -- (2.62,-6.7);
    \node[rung] at (0,0) {entit\`a \textit{(entity)}};
    \node[rung] at (0,-1.2) {oggetto \textit{(object)}};
    \node[rung] at (0,-2.4) {strumento musicale \textit{(musical instrument)}};
    \node[rung] at (0,-3.6) {strumento a corde \textit{(string instrument)}};
    \node[seed] at (0,-4.8) {CHITARRA \textit{(guitar)}};
    \node[rung] at (0,-6.0) {chitarra elettrica \textit{(electric guitar)}};
    \draw[-{Stealth[length=2mm]}, thick, teal!70!black] (3.0,-4.6) -- (3.0,0.2) node[midway, right, font=\scriptsize, align=left]{generalization\\(hypernyms)};
    \draw[-{Stealth[length=2mm]}, thick, purple!70!black] (3.0,-5.0) -- (3.0,-6.2) node[midway, right, font=\scriptsize, align=left]{specification\\(hyponyms)};
  \end{tikzpicture}
  \caption{A ladder for the seed word \textit{chitarra} `guitar'.}
  \label{fig:ladder_example}
\end{subfigure}
\caption{The Word Ladders task. (a) Screenshot of the in-game instructions (Italian interface), showing a ladder built on the seed word \textit{gatto} `cat', reproduced from \cite{genovese_gamification} (CC BY 4.0). (b) A ladder submitted, identically, by 17 players for the seed word \textit{chitarra} `guitar'. Words above the seed word are increasingly general (hypernyms: a guitar \textit{is a type of} string instrument, which \textit{is a type of} musical instrument), words below it increasingly specific (hyponyms: an electric guitar \textit{is a type of} guitar); English glosses in parentheses.}
\Description{Left: phone screenshot of an orange wooden ladder on a mountain background with rungs labelled animale, mammifero, felino, GATTO, persiano, above an on-screen keyboard. Right: schematic ladder with rungs entità, oggetto, strumento musicale, strumento a corde, CHITARRA (highlighted), chitarra elettrica, with an upward arrow labelled generalization and a downward arrow labelled specification.}
\label{fig:ladder}
\end{figure}

In each match the player receives a prompt word together with its dictionary gloss, whenever needed, which disambiguates the intended sense (e.g., \textit{mouse} as an animal rather than a device). The prompt sits in a fixed position in the middle of an empty ladder (Figure~\ref{fig:ladder}). The player adds rungs above the prompt for more general words and below it for more specific words, and can type into, delete or drag any rung to reorder it. In linguistic terms, a word that names a broader category including the prompt is a \textit{hypernym} of it, and a word that names a narrower category included in the prompt is a \textit{hyponym}. In Figure~\ref{fig:ladder}b, \textit{strumento musicale} `musical instrument' is a hypernym of \textit{chitarra} `guitar', because every guitar is a musical instrument, and \textit{chitarra elettrica} `electric guitar' is a hyponym of it, because every electric guitar is a guitar. The test that players are taught is simply ``X is a type of Y''. Moving up the ladder is \textit{generalization}, moving down is \textit{specification}. The rules shown to players are summarized as follows:
\begin{enumerate}
\item Build a ladder by adding words on each step; not all words earn points, so choose carefully.
\item Above the prompt, add increasingly general words. Starting from \textit{APPLE}, you can add \textit{fruit}, then \textit{food} above \textit{fruit}, and \textit{object} above \textit{food}. Think: ``the word I just added describes a type of\ldots''
\item Below the prompt, be more specific: \textit{Granny Smith} is a type of apple.
\item The longer your ladder, the more points you earn, so challenge yourself and your friends.
\item If unsure, watch the graphic tutorial.
\end{enumerate}
The game can be played in Italian or English. Language is selected per game, and the two languages have separate prompt pools and semantic graphs.

\subsection{Game modes}
\label{sec:modes}
The objective is the same in all three modes: build the longest ladder of valid words from a given prompt. The modes differ in their social structure.
\begin{itemize}
    \item \textbf{Individual game.} The player plays against the system, with a 120-second timer. The timer was extended from the 60 seconds of the beta version on the basis of the debriefing sessions reported in \cite{genovese_gamification}.
    \item \textbf{Challenge (1 vs.\ 1).} An asynchronous, turn-based match of three rounds against a chosen user or a randomly drawn opponent. Each turn lasts 90 seconds. The difficulty is set by the weaker player's level, and the three prompts are fixed when the match starts, so both players face the same words. The winner has the higher total score, with total time as a tie-breaker. A player who is inactive for 24 hours forfeits the match.
    \item \textbf{Group game.} A synchronous round for 2 to 10 players who join a named group created by one of them, which suits classroom use. All players build a ladder on the same prompt within 90 seconds, and a ranking is shown at the end.
\end{itemize}

\subsection{Game elements}
Table~\ref{tab:elements} lists the game elements implemented in the released app and the motivational function each one was meant to serve.

\begin{table}[t]
\caption{Game elements implemented in Word Ladders and their intended function.}
\label{tab:elements}
\begin{tabular}{p{0.2\linewidth}p{0.45\linewidth}p{0.27\linewidth}}
\toprule
\textbf{Element} & \textbf{Implementation} & \textbf{Intended function} \\
\midrule
Points & A 0--100 score per ladder, which translates into a 1-to-5 stars feedback to users & Immediate feedback on length and validity \\
Levels & 50 difficulty levels of at least ten prompts each; a minimum score unlocks the next level & Progression; adaptive difficulty \\
Badges & First game; quick game; ``climber'' badges after 5, 20 and 50 ladders; first challenge won & Goal setting; milestones \\
Leaderboard & Top 100 players, filterable by language, education and profession & Social comparison with peers \\
Progress & Monthly average score, best ladder of the month, badges earned this month & Self-monitoring of improvement \\
Example ladder for the first 10 games & A curated model ladder shown after a match, for selected prompts & Learning from feedback \\
Competition & Challenge and group modes & Social motivation \\
Audiovisual & Ladder-and-mountain theme; three background tracks (menus, single-player and multiplayer screens) & Atmosphere; mode identity \\
\bottomrule
\end{tabular}
\end{table}

Two choices deserve comment. Filtering the leaderboard by survey information lets players compare themselves with \textit{similar} players (e.g., other high-school students), turning research metadata into a game feature and a reason to complete the survey. The example ladder shown after a match makes the target relation explicit and turns the game into a light-weight vocabulary exercise.

\subsection{Seed words}
\label{sec:seeds}
The prompts from which ladders start are called \textit{seed words}. Seed words were drawn from the dataset of English lemmas rated for concreteness by \citet{brysbaert2014concreteness}, for which many other psycholinguistic norms are available. Seed words also need a reference graph for scoring, built from the IS-A chains of MultiWordNet 1.5.0 \cite{MultiWordNet_2002}, a multilingual lexical database aligned with Princeton WordNet 1.6 (CC BY 3.0). Words without a usable hierarchy, as well as over-connected synsets, were therefore discarded. The Italian seed words and graphs were derived from the English ones through the MultiWordNet alignment, so the Italian graphs inherit the English structure. Because the game is played by minors, the candidate list was further filtered to remove words that could be problematic for them (violent, sexual, taboo or otherwise sensitive words, as well as swearwords), with automatic and manual checks. These followed the guidelines produced by Ipsos MORI for Ofcom (\textit{Public attitudes towards offensive language on TV and radio: Quick reference guide}) \cite{ofcom2021offensive}, the advice of our external ethics advisor (Trilateral Research) and the requirements of the Ethics Committee of the University of Bologna (prot.\ n.\ 0121435 of 20 May 2022). Prompts that later proved problematic, such as poor Italian translations, can be withdrawn through a blacklist. The pool used in the game is therefore considerably smaller than the candidate list (18,497 candidates) and includes 7,617 seed words. These, however, only define where a ladder starts: the words that players add above and below them are free and not restricted to any list.

\subsection{Difficulty levels}
Prompts are presented in a progression. Every new player first plays the same ten seed words, all highly frequent and familiar nouns (e.g., \textit{mela} `apple', \textit{volpe} `fox', \textit{chitarra} `guitar', \textit{giallo} `yellow', \textit{festa} `party', \textit{compito} `task'). These shared entry prompts double as an onboarding sequence and as a common benchmark on which every player's ladders can be compared. The remaining seed words are distributed over 50 levels of increasing difficulty, defined by a series of nested rankings. Concrete words come before abstract ones, and high-frequency words before low-frequency ones. Players therefore build ladders on words like \textit{banana} or \textit{wolf} long before they meet words like \textit{entropy} or \textit{insinuation}. At each level a player is shown at least ten words and must reach a minimum score to unlock the next level, so the difficulty of the task follows the player's demonstrated skill.

\section{Crowd-Validated Scoring}
\label{sec:scoring}
\subsection{A semantic graph that grows with play}
Scoring a generative linguistic task needs a reference against which answers can be checked. Word Ladders stores one directed graph per prompt and language. The prompt is the central node, with one set of arcs towards more general words (hypernyms) and another towards more specific words (hyponyms). Each graph is initialized from the IS-A chains of MultiWordNet that pass through the prompt. Every node and arc then records whether it is \textit{trusted} and how many times players have used it. MultiWordNet elements are trusted from the start. Every submitted ladder is folded back into the graph: new words become new nodes and new word pairs become new arcs, both initially untrusted, and the use counts of existing nodes and arcs are incremented. A word or word pair contributed by players becomes trusted once it has been used 20 times. If many players place \textit{Fuji} below \textit{apple}, the pair becomes valid even though it is absent from MultiWordNet. In this way the community extends the expert taxonomy with the vocabulary that speakers actually know.

\subsection{Validating a ladder}
A submitted ladder is first normalized (lower-cased, trimmed, duplicates removed). It is then walked outwards from the prompt in both directions. Each pair of adjacent words, from the word nearer the prompt to the word further from it, counts as \textit{supported} if (a)~the arc already exists in the graph, or (b)~a path between the two words exists through trusted arcs only. Case (b) accepts \textit{transitive} steps: in a trusted chain \textit{house} $\rightarrow$ \textit{building} $\rightarrow$ \textit{thing} $\rightarrow$ \textit{entity}, a ladder that goes directly from \textit{building} to \textit{entity} is accepted, because skipping a level of the hierarchy is a coarser but still correct abstraction step. An unsupported word breaks the chain, and the words beyond it in the same direction are not credited. The validated length $u_{v}$ is 1 (the prompt) plus the number of supported pairs. The raw length $u_{l}$ is the number of distinct words submitted.

\subsection{Score function}
The score combines the validated length and the raw length, weighting them according to how much is known about the prompt. Let $n_p$ be the number of times the prompt has been played before, and $m$ the longest trusted ladder known for the prompt. Then
\begin{equation}
    w = \min\!\left(\max\!\left(\frac{n_p}{G},\, 0.2\right),\, 0.8\right),
\end{equation}
\begin{equation}
    s = \mathrm{round}\!\left(100 \cdot \left[\, w\,\frac{\min(u_{v}, m)}{m} + (1-w)\,\frac{\min(u_{l}, m)}{m}\,\right]\right),
\end{equation}
with $G = 360$. The score $s$ ranges from 0 to 100. The weight $w$ on the validated length rises with play. For prompts played 72 times or fewer, the score is 20\% validated length and 80\% raw length, which is generous. From 288 plays onwards it is 80\% validated length and 20\% raw length, which is strict (Table~\ref{tab:weights}).

\begin{table}[t]
\caption{Weight of the validated length in the score as a function of how often a prompt has been played ($G=360$), and resulting score for a six-word ladder of which only the prompt is validated ($m=6$).}
\label{tab:weights}
\begin{tabular}{rccc}
\toprule
Previous plays $n_p$ & $w$ (validated) & $1-w$ (raw) & Score of a fully unsupported ladder \\
\midrule
0--72 & 0.20 & 0.80 & 83 \\
100 & 0.28 & 0.72 & 77 \\
200 & 0.56 & 0.44 & 54 \\
$\geq$288 & 0.80 & 0.20 & 33 \\
\bottomrule
\end{tabular}
\end{table}

This design reflects a gamification trade-off. When the graph knows little about a prompt, penalizing words it cannot yet validate would discourage exactly the novel contributions the project needs, so the score mainly rewards effort, i.e., long ladders. As evidence accumulates, the score increasingly rewards agreement with the validated graph, which is meant to nudge players towards the IS-A relation. Whether players actually learn to use the relation is a different question, which the score alone cannot answer. A time bonus present in early versions was removed, so that the score depends only on what players write.

\section{Architecture and Research Back-Office}
\label{sec:architecture}
\subsection{Service implementation and data access}
The client is a React Native\footnote{\url{https://reactnative.dev}} app for Android and iOS that holds no domain logic: it sends the ordered list of words and the position of the prompt, and displays the result. A Node.js\footnote{\url{https://nodejs.org}} game server owns the semantic graphs, scoring, game modes and gamification logic, and stores all data in the Database (MongoDB\footnote{\url{https://www.mongodb.com}}), hosted on a dedicated AWS instance in the European Union. All gameplay runs over a single WebSocket connection, which lets the server push updates to every member of a group in real time. The code was refactored by the external studio Synesthesia, which also published the app on the stores. Researchers export plays, survey responses and (non-identifying) player records as JSON or CSV through an authenticated, read-only research API that is open only to accounts explicitly enabled for research; generic API clients (e.g., Postman) can be used to query it.

\subsection{Privacy}
Players register with a self-chosen pseudonymous username, a password and their date of birth, and accept the terms of use, the privacy policy and an information sheet on the research purpose; for players under 18, a parent or guardian is asked to confirm the registration (see the Ethics statement). After their first completed game, they are invited to fill in a one-off survey on education, profession, reading habits (books read per year, in four bands) and native language. The app does not collect e-mail addresses, phone numbers or geolocation, and IP addresses are not stored. The data are therefore pseudonymous rather than anonymous in the sense of the GDPR, since the date of birth is personal data. Every ladder is stored with the player's pseudonym, a timestamp, the language, the game mode, the score and the number of previous plays of the prompt, which is needed to reconstruct how a score was computed.

\subsection{The curation dashboard}
\begin{figure}[t]
\centering
\resizebox{\linewidth}{!}{%
\begin{tikzpicture}[
  node distance=5mm and 6mm,
  box/.style={draw=black!55, rounded corners=2pt, fill=black!4, align=center, font=\footnotesize, minimum height=11mm, text width=24mm},
  hl/.style={box, fill=blue!8, draw=blue!60!black},
  st/.style={font=\scriptsize\itshape, text=black!65, align=center},
  arr/.style={-{Stealth[length=2mm]}, thick, black!60}
]
\node[box] (game) {Database\\(MongoDB)\\plays, players, survey};
\node[box, right=of game] (imp) {Nightly import\\via research API\\(dedup. by ID)};
\node[box, right=of imp] (auto) {Automatic checks\\repeated words, loops};
\node[hl, right=of auto] (man) {Manual review\\and correction\\in the dashboard};
\node[hl, below=of man] (llm) {Automatic\\validation\\(experimental)};
\node[box, right=of man] (clean) {Curated ladders};
\node[box, above right=3mm and 6mm of clean] (spec) {Specificity\\measures};
\node[box, below right=3mm and 6mm of clean] (viz) {Public graph\\visualization};
\draw[arr] (game) -- (imp);
\draw[arr] (imp) -- (auto);
\draw[arr] (auto) -- (man);
\draw[arr] (llm) -- (man);
\draw[arr] (man) -- (clean);
\draw[arr] (clean) -- (spec);
\draw[arr] (clean) -- (viz);
\node[st, below=1mm of auto] {\textit{raw} $\rightarrow$ \textit{system-validated}\\ / \textit{system-rejected}};
\node[st, above=1mm of man] {\textit{manually-validated} / \textit{manually-rejected}};
\node[st, below=1mm of imp] {daily};
\end{tikzpicture}%
}
\caption{Curation pipeline of the research back-office. Raw ladders are imported nightly from the Database (MongoDB) through the read-only research API, checked automatically, and then reviewed and corrected by researchers in the dashboard. Every edit triggers re-validation and records the provenance of the decision. Automatic validation with language models was tested as a way to scale the review, but manual curation remained necessary (Section~\ref{sec:curation}). Curated ladders feed the specificity measures and the public graph visualization.}
\Description{Flow diagram: Database (MongoDB), nightly import, automatic checks, manual review in the dashboard (supported by experimental automatic validation), curated ladders, which feed specificity measures and a public graph visualization.}
\label{fig:dashboard}
\end{figure}
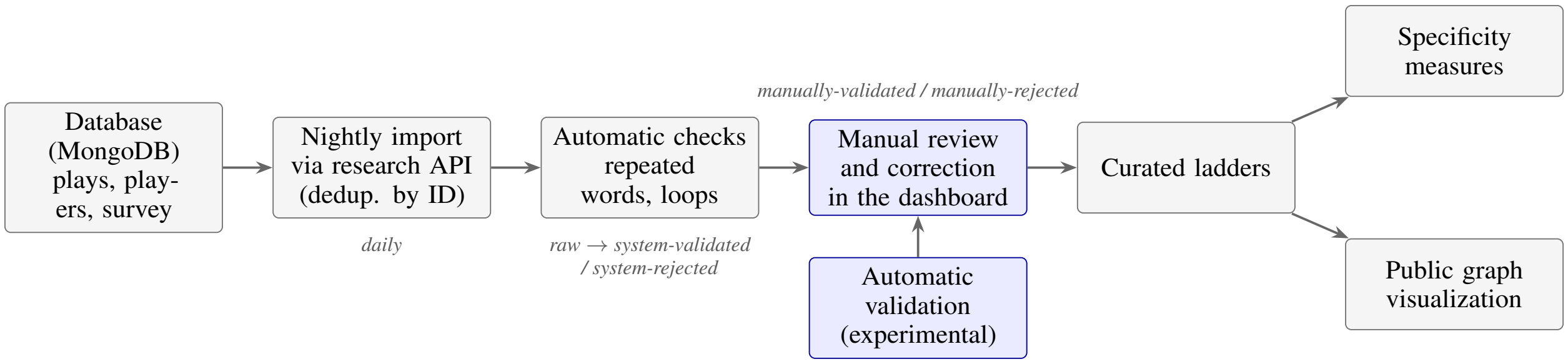

\begin{figure}[t]
\centering
\begin{subfigure}{\linewidth}
  \centering
  \includegraphics[width=0.9\linewidth]{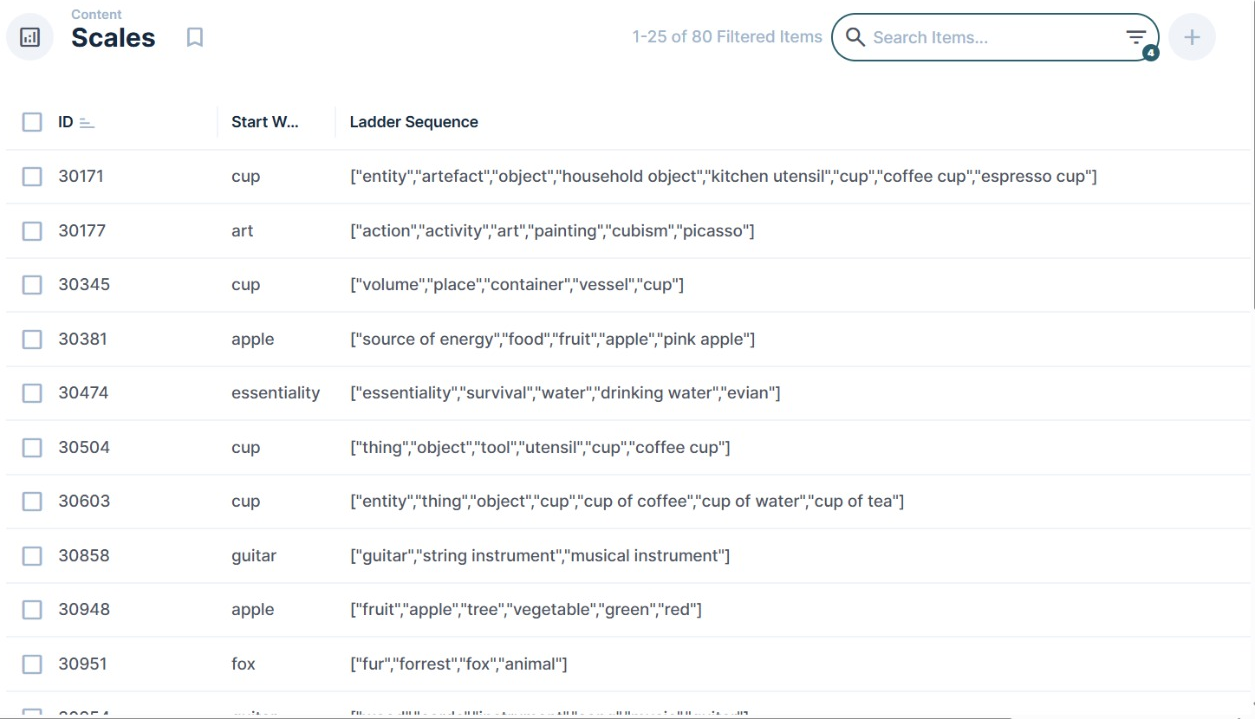}
  \caption{Table view of the imported ladders (\textit{scales}).}
  \label{fig:dashboard_table}
\end{subfigure}

\vspace{2mm}
\begin{subfigure}{\linewidth}
  \centering
  \includegraphics[width=0.5\linewidth]{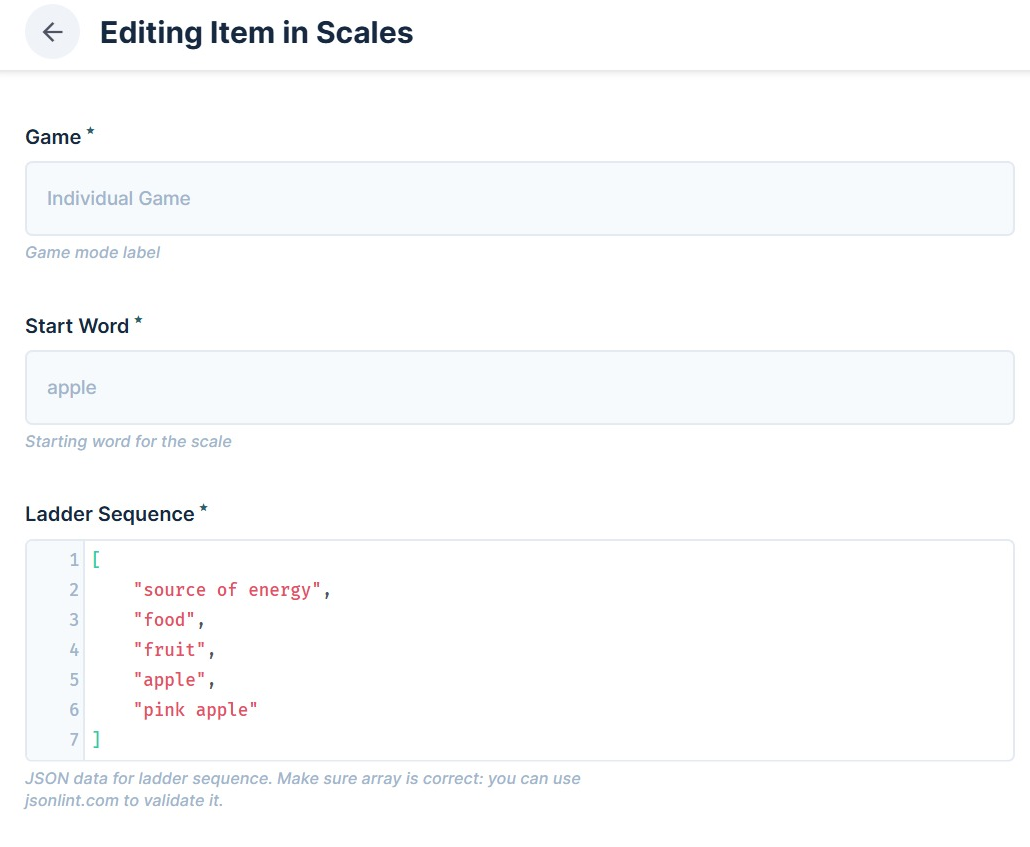}
  \caption{Editing a single ladder.}
  \label{fig:dashboard_edit}
\end{subfigure}
\caption{The curation dashboard (cropped). (a) Researchers browse and filter the imported ladders, here English ladders for seed words such as \textit{cup}, \textit{art}, \textit{apple}, \textit{guitar} and \textit{fox}. (b) A single ladder can be inspected and corrected; every edit triggers re-validation and is logged.}
\Description{Two screenshots of a light-themed web back-office. (a) A table with columns ID, start word and ladder sequence, e.g., cup with entity, artefact, object, household object, kitchen utensil, cup, coffee cup, espresso cup. (b) An edit form showing Game: Individual Game, Start Word: apple, and the ladder sequence source of energy, food, fruit, apple, pink apple as a JSON array.}
\label{fig:dashboard_screenshot}
\end{figure}

To make the data usable for linguistic analysis, we set up a research back-office based on the open-source data platform Directus\footnote{\url{https://directus.io}} with a PostgreSQL database (Figure~\ref{fig:dashboard}). Scheduled jobs import new plays, players and survey responses from the research API every night. The dashboard therefore holds a denormalized, human-readable copy of the data, in which usernames are never present. Each imported ladder is first checked automatically, and ladders with repeated words or loops are marked as \textit{system-rejected}. Researchers then review ladders in the dashboard's table interface (Figure~\ref{fig:dashboard_screenshot}), filtering by prompt, mode, score or status. They can correct or reject a ladder. Any edit triggers an automatic re-validation and records a \textit{manually-validated} or \textit{manually-rejected} status. The provenance of every decision (automatic or manual) is therefore preserved, and an audit log records every import batch and validation decision. Role-based access separates administrators, analysts who can review and correct ladders, and the service account used by the import jobs.

\section{Deployment and Collected Data}
\label{sec:deployment}
\subsection{Deployment}
After testing sessions in 2022--2023, Word Ladders was released on the stores in early September 2023 and disseminated through public engagement events, social media and schools. It was introduced in 84 classes across three Italian regions, from the 5th grade of primary school to high school. The same task was also administered on paper to children aged 9--13 in a longitudinal school study \cite{villani2025cogsci, villani2026applied}. Data collection is now in its concluding phase. The figures below refer to the exports of November 2026.

\subsection{Players}
\begin{figure*}[t]
\centering
\begin{subfigure}{.49\linewidth}
  \centering
  \includegraphics[width=\linewidth]{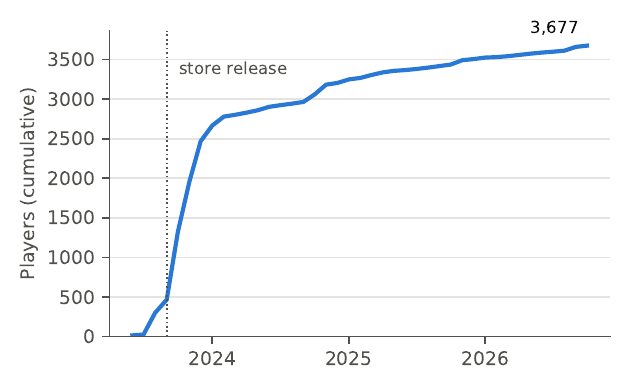}
  \caption{Cumulative number of players (survey completions).}
  \label{fig:sub_players}
\end{subfigure}\hfill
\begin{subfigure}{.49\linewidth}
  \centering
  \includegraphics[width=\linewidth]{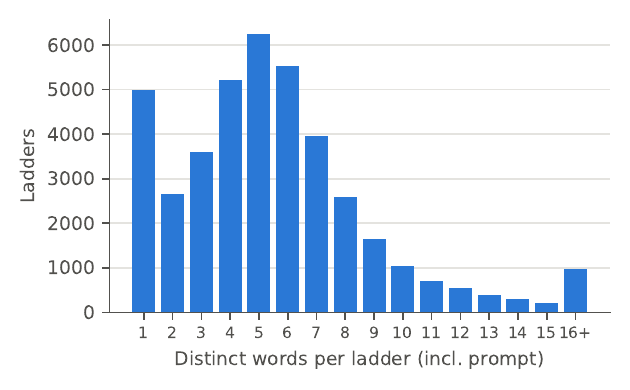}
  \caption{Number of distinct words per ladder (raw data).}
  \label{fig:sub_length}
\end{subfigure}
\caption{(a) Growth of the player base from June 2023 to October 2026. (b) Distribution of ladder length in the 40,635 raw ladders, including the prompt.}
\Description{Left: cumulative curve rising steeply after the September 2023 store release to about 2,500 by end of 2023, then slowly to 3,677 by October 2026. Right: histogram of ladder lengths peaking at five words, with about 5,000 ladders containing only the prompt.}
\label{fig:growth}
\end{figure*}

\begin{figure*}[t]
\centering
\begin{subfigure}{.49\linewidth}
  \centering
  \includegraphics[width=\linewidth]{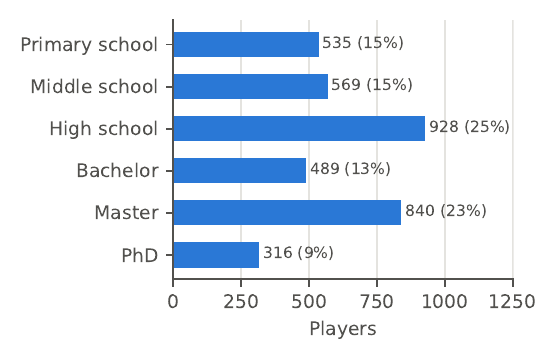}
  \caption{Highest education level.}
  \label{fig:sub_edu}
\end{subfigure}\hfill
\begin{subfigure}{.49\linewidth}
  \centering
  \includegraphics[width=\linewidth]{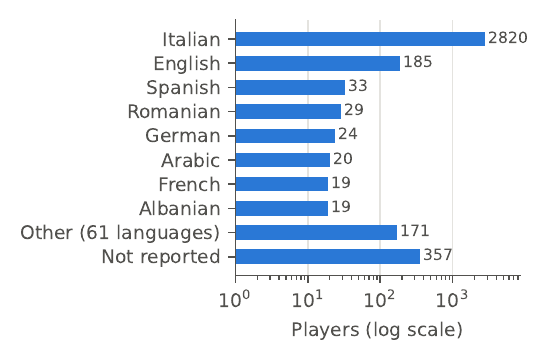}
  \caption{Native language (log scale).}
  \label{fig:sub_lang}
\end{subfigure}
\caption{Education (a) and native language (b) of the 3,677 players who completed the survey.}
\Description{Two horizontal bar charts. Education: high school 25\%, master 23\%, middle school 15\%, primary school 15\%, bachelor 13\%, PhD 9\%. Native language: Italian 2,820, English 185, then Spanish, Romanian, German, Arabic, French and Albanian with fewer than 35 each, 171 players with other languages and 357 not reported.}
\label{fig:demo}
\end{figure*}

In total, 4,449 player accounts are registered in the app, and 3,677 players completed the sociodemographic survey (Figure~\ref{fig:growth}a), 72 of whom later deleted their account. Since the survey is offered after the first completed game and is not mandatory, the sociodemographic figures below refer to this subset. Among accounts with a plausible date of birth (between 5 and 95 years at registration), the median age at registration is 26, and 16\% of players were minors. Growth was steep in the first months after release, reaching about 2,500 players by the end of 2023, largely thanks to school campaigns. It then continued more slowly, with further jumps in coincidence with new dissemination activities. Figure~\ref{fig:demo} summarizes the players' education and native language. The education profile is broad: 30\% of players report at most a middle-school diploma and 9\% a PhD. The first figure, however, partly reflects use in schools and partly a default-answer artefact: \textit{Primary school diploma} is the first option of the list, and 11.6\% of respondents chose the first option of both the education and the profession lists (Section~\ref{sec:discussion}). Italian is the native language of 77\% of players, English of 5\%, and 67 other native languages are declared, although some of these declarations are implausible (Section~\ref{sec:discussion}). On reading habits, 36\% of players fall in the lowest of the four bands of books read per year and 20\% in the highest. Among professions, 48\% of players chose ``Other''. As discussed in Section~\ref{sec:discussion}, these self-reports must be interpreted with caution.

\subsection{Ladders}
The raw ladder collection contains 40,635 ladders on 2,543 distinct prompt words (Table~\ref{table:played}). About 92\% of the ladders are in Italian. The median ladder contains five distinct words including the prompt (mean 5.6, Figure~\ref{fig:growth}b). Players go up more than they go down: on average they add 3.3 words above the prompt and 1.5 below it (counting tokens, hence slightly more than the mean number of distinct words). This asymmetry is expected if most seed words, especially the entry prompts, name basic-level categories \cite{rosch1976basic}: superordinates are few and shared (\textit{fruit}, \textit{food}, \textit{object}, \textit{entity}), whereas subordinates require specific knowledge and often turn into varieties, brands or proper names (\textit{Granny Smith}). Generic top-level words such as \textit{entity} or \textit{thing} also offer an easy way to lengthen a ladder upwards. Overall, the raw ladders contain 234,287 word tokens and 38,427 unique word forms (after lower-casing and trimming), of which 35,884 never occur as a prompt. Players' vocabulary thus goes well beyond the seed list: 14,204 unique forms are multi-word expressions (e.g., \textit{essere vivente} `living being', \textit{chitarra elettrica} `electric guitar'), which no single-word list could anticipate. The distribution has a long tail. 11,389 forms occur at least twice and 4,572 at least five times, whereas 27,038 (70\%) occur only once. These hapaxes include rare but valid words as well as noise, which is one of the reasons why curation is needed (Section~\ref{sec:curation}). Crucially for the goals of ABSTRACTION, many player-produced words recur often enough to support position-based specificity metrics. Some 12\% of the ladders contain only the prompt, i.e., the player submitted nothing, and 2.8\% contain repeated words. The data are highly concentrated. The shared entry prompts that every player meets first (Section~\ref{sec:design}), such as \textit{mela} `apple' (4,138 ladders), \textit{volpe} `fox' (3,578) and \textit{chitarra} `guitar' (2,981), together with their English counterparts, account for more than half of all ladders. Prompts at higher levels were reached by fewer players, and 1,003 prompts were played only once, by advanced players. This concentration is useful for analysis: on the entry prompts, thousands of ladders are available to estimate how speakers vary in the categories they produce. In an earlier snapshot of the data (February 2024, about 34,000 games), 83\% of games were played in the individual mode, 15\% in challenge mode and 2\% in group mode. Registrations were concentrated in the first months after release: 65\% of the 4,449 accounts were created in 2023 and 73\% by the end of February 2024, with smaller later peaks in coincidence with dissemination activities, e.g., in the last quarter of 2024. Of the accounts still registered, 81\% completed the survey, which is offered only after the first completed game; since the survey is optional, this is a lower bound on the share of registered players who completed at least one game. 

\begin{table}[t]
\caption{Summary of the data collected with Word Ladders (exports of November 2026). Language shares are estimated from the prompt and ladder vocabulary.}
\label{table:played}
\begin{tabular}{lr}
\toprule
\multicolumn{2}{c}{\textbf{Players}} \\
\midrule
Registered players & 4,449 \\
Players who completed the survey & 3,677 \\
Period covered & Jun 2023 -- Oct 2026 \\
Native languages declared (incl.\ implausible) & 69 \\
\midrule
\multicolumn{2}{c}{\textbf{Ladders (raw, before curation)}} \\
\midrule
Ladders & 40,635 \\
\quad in Italian / English (estimated) & $\approx$ 37,400 / 3,300 \\
Distinct seed words played & 2,543 \\
Word tokens in ladders & 234,287 \\
Unique word forms (lower-cased) & 38,427 \\
\quad not used as prompts & 35,884 \\
\quad multi-word expressions & 14,204 \\
\quad occurring once / $\geq$ 5 times & 27,038 / 4,572 \\
\multicolumn{2}{l}{\textit{Candidates for specificity metrics} (in ladders of $\geq$ 3 words)} \\
\quad in $\geq$ 5 / $\geq$ 10 ladders & 4,358 / 2,338 \\
\quad of which never used as seed words & 3,445 / 1,829 \\
Median / mean length (distinct words, incl.\ prompt) & 5 / 5.6 \\
Mean words above / below the prompt & 3.3 / 1.5 \\
Ladders containing only the prompt & 12.3\% \\
Ladders with repeated words & 2.8\% \\
\bottomrule
\end{tabular}
\end{table}

\section{Curation, Specificity and Public Visualization}
\label{sec:curation}
\subsection{Curation}
Like most data collected in the wild, the raw ladders need curation before they can be used as a linguistic resource. Curation is being finalized in the dashboard described in Section~\ref{sec:architecture}. The manual cleaning scheme, the reliability of the annotation, and a qualitative analysis of what players produce are the topic of a companion paper \cite{occhipinti_underreview} and are not discussed here. In parallel, language models, in particular encoders, were tested to automate the validation of ladders \cite{puccetti_underreview}. Their judgements did not prove reliable enough to replace human ones, so the cleaning is being carried out manually.

\subsection{Specificity measures}
From the curated ladders, production-based measures of word specificity will be derived \cite{occhipinti_inprep}. Intuitively, a word that is systematically placed near the top of ladders is highly general, and a word systematically placed near the bottom is highly specific. Because players add words freely, such measures are not limited to the seed words. In the raw data, about 4,400 words occur in at least five ladders, and about 2,300 in at least ten, most of which are not seed words (Section~\ref{sec:deployment}); the final numbers will depend on curation. The measures are not meant to replace our Best-Worst Scaling norms. They will be correlated with the human \cite{bolognesi2023specificity, specificity_en} and LLM-generated \cite{ravelli2024yet, ravelli_underreview} ratings, with WordNet depth \cite{bolognesi2020abstraction} and with LLM-generated ladders \cite{puccetti2025wordnet}. They can also be broken down by player population.

\subsection{Public visualization}
\begin{figure}[tbp]
\centering
\begin{subfigure}{\linewidth}
  \centering
  \includegraphics[width=0.9\linewidth]{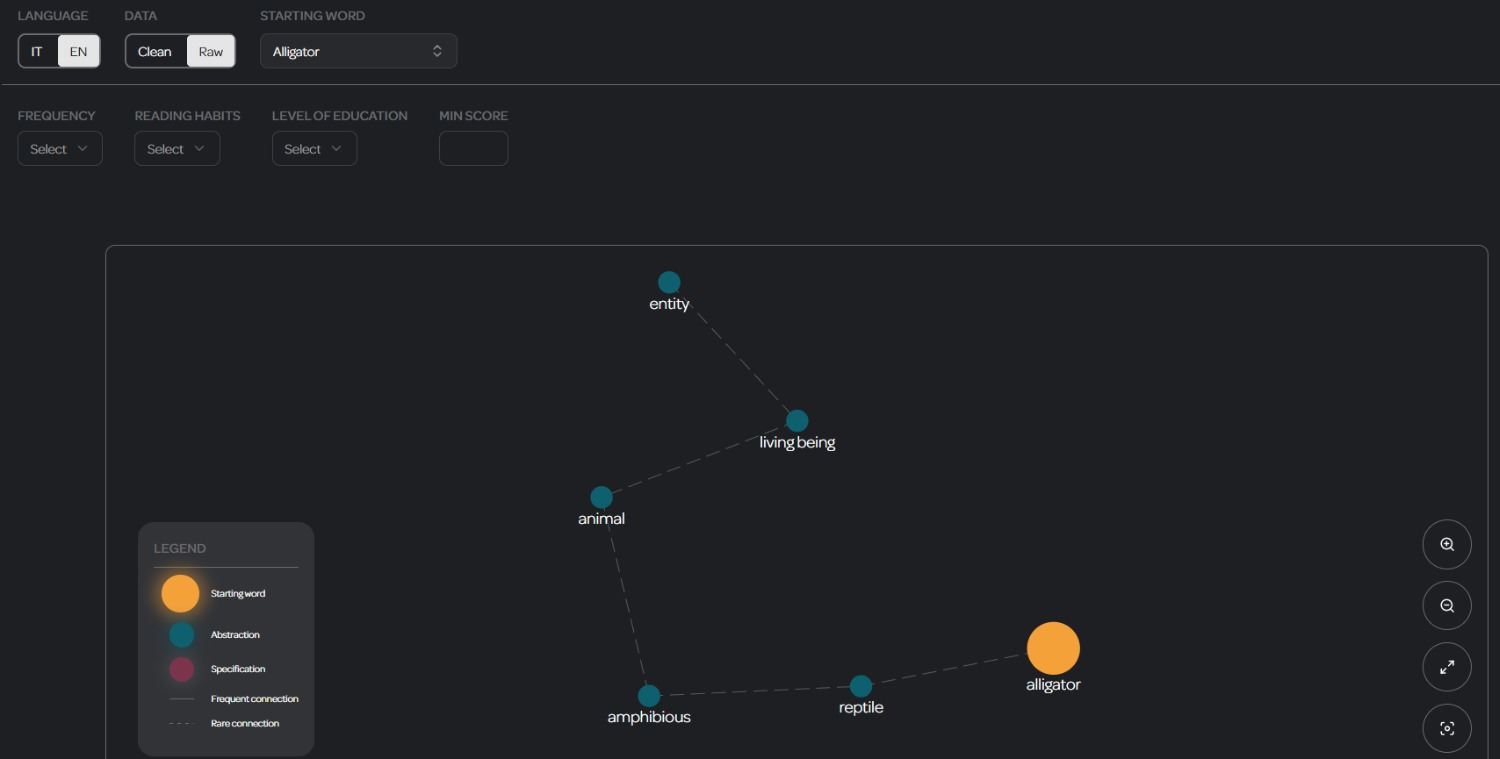}
  \caption{Raw data.}
  \label{fig:dataviz_raw}
\end{subfigure}

\vspace{2mm}
\begin{subfigure}{\linewidth}
  \centering
  \includegraphics[width=0.9\linewidth]{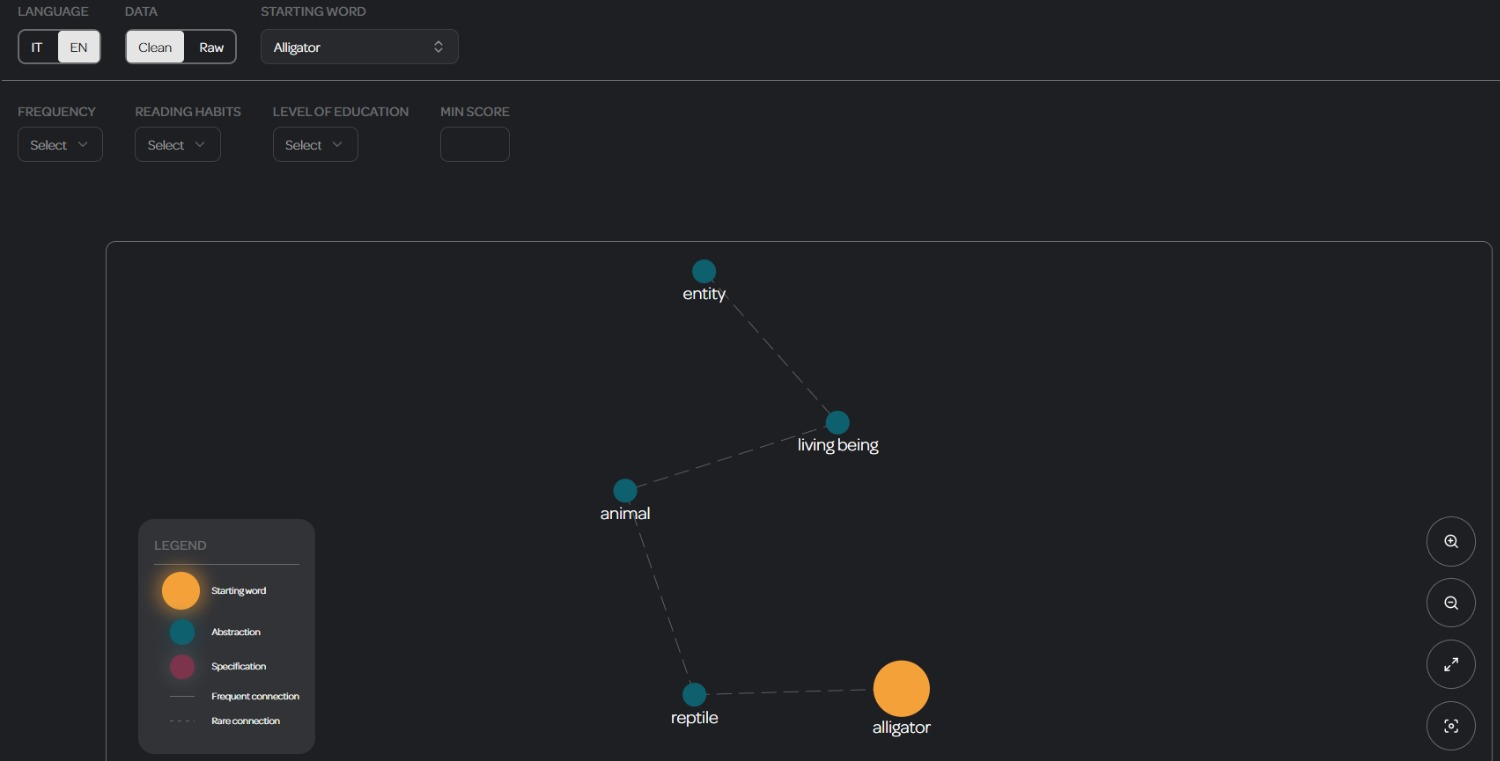}
  \caption{Clean data.}
  \label{fig:dataviz_clean}
\end{subfigure}
\caption{The public data visualization for the English seed word \textit{alligator} (orange node). Teal nodes are words that players placed above the seed word (labelled \textit{Abstraction} in the interface, i.e., generalization); purple nodes, not present in this example, mark words placed below it (\textit{Specification}). Solid and dashed lines mark frequent and rare connections. (a) In the raw data, the chain includes \textit{amphibious}. (b) In the clean data, this step has been removed. The controls at the top switch language, data version and seed word, and filter ladders by word frequency, players' reading habits and level of education, and minimum score.}
\Description{Two dark-themed screenshots of an interactive network visualization with controls for language (IT/EN), data (Clean/Raw), starting word (Alligator), and filters for frequency, reading habits, level of education and minimum score. (a) Raw: alligator connected to reptile, amphibious, animal, living being, entity. (b) Clean: alligator connected to reptile, animal, living being, entity. A legend lists starting word, abstraction, specification, frequent connection and rare connection.}
\label{fig:dataviz}
\end{figure}

The data are also made public through an interactive graph visualization on the ABSTRACTION website\footnote{\url{https://abstractionproject.eu/datavisualization}} (Figure~\ref{fig:dataviz}). For each prompt, it draws the same structure that the game server uses to score ladders (Section~\ref{sec:scoring}). The seed word is the central node. Words placed above it (generalization, labelled \textit{Abstraction} in the interface) and below it (\textit{Specification}) are shown in different colours, and connections between words are drawn as solid or dashed lines depending on how frequently players produced them. Visitors can switch between Italian and English, choose any seed word, toggle between \textit{raw} and \textit{clean} data, and filter the ladders by word frequency, by the reading habits and level of education of the players who produced them, and by a minimum ladder score. Figure~\ref{fig:dataviz} shows the English graph for \textit{alligator}. In the raw data, players climb from \textit{alligator} through \textit{reptile} and \textit{amphibious} to \textit{animal}, \textit{living being} and \textit{entity}. In the clean data, \textit{amphibious}, which does not stand in an IS-A relation with \textit{alligator}, has been removed, leaving a well-formed chain. The visualization thus makes the effect of curation visible to non-specialists, and it is also a way of giving something back to the players and schools who contributed the data.

\section{Word Ladders as the Hub of Connected Studies}
\label{sec:llm}
\label{sec:adapt}
At the start of ABSTRACTION, we conceived Word Ladders as the main source of specificity metrics. In practice, collecting and cleaning game data proved demanding, and we collected our specificity norms with a classic method, Best-Worst Scaling \cite{bolognesi2023specificity, specificity_en}. The app instead became a \textit{hub}: a single task, shared across media and populations, that served as a starting point and a training ground for a series of connected studies (Table~\ref{tab:ecosystem}). These studies follow three strands.

\begin{table}[t]
\caption{Connected studies of the ABSTRACTION group on language-mediated abstraction, grouped by their relation to the Word Ladders task.}
\label{tab:ecosystem}
\begin{tabular}{p{0.3\linewidth}p{0.62\linewidth}}
\toprule
\textbf{Study} & \textbf{Contribution} \\
\midrule
\multicolumn{2}{l}{\textit{The task with humans: app, classroom and paper}} \\
\citet{genovese_gamification} & Gamified app vs.\ online survey: more data, comparable quality, more motivated participants \\
\citet{villani2025cogsci, villani2026applied} & Paper-based ladders by children aged 9--13, longitudinal \\
\citet{loia2026misspelling} & Misspelling patterns in the game data across sociodemographic groups \\
\citet{occhipinti_underreview} & Manual cleaning scheme and qualitative analysis of the game data \\
\citet{occhipinti_inprep} & Production-based specificity measures from ladders \\
\midrule
\multicolumn{2}{l}{\textit{Scaling up with AI}} \\
\citet{puccetti2025wordnet} & LLMs play Word Ladders while impersonating 45 speaker personas \\
\citet{ravelli2024yet, ravelli_underreview} & LLMs approximate specificity judgements, incl.\ Best-Worst Scaling \\
\citet{puccetti_underreview} & Encoder models to automate the validation of ladders \\
\citet{puccetti2024abricot} & Benchmark of abstractness and inclusiveness in context for LLMs \\
\citet{pedrotti2025humans, collacciani2024quantifying, rambelli2024compounds} & Humans vs.\ LLMs on categories, generalizations and compounds \\
\citet{sommerauer2025simulating} & Abstraction and stereotypes in LLM texts generated with personas \\
\citet{collacciani2023interpretation} & Generics and quantifiers in masked language models \\
\midrule
\multicolumn{2}{l}{\textit{Theory, norms and processing}} \\
\citet{bolognesi2020abstraction, villani2024semantic, bolognesi2025beyond, villani2026specificity} & Concreteness and specificity as distinct dimensions \\
\citet{bolognesi2026abstraction} & Cognitive delegation of abstraction to language models \\
\citet{bolognesi2023specificity, specificity_en} & Specificity norms for Italian and English (Best-Worst Scaling) \\
\citet{rambelli2023contextual, rambelli2024contextual, collacciani2024specifying} & Specificity in corpora and in context \\
\citet{lamarra2026specificity, lamarra2025concrete, lamarra_underreview}, \citet{mazzuca2025abstractness, mazzuca2024abstract}, \citet{occhipinti2026children, occhipinti2026cogsci} & Concreteness and specificity in processing, conversation and children's reading \\
\midrule
\multicolumn{2}{l}{\textit{Other publications of the group}} \\
\citet{banks2023consensus} & Consensus paper on abstract concepts \\
\citet{reilly2025semantic} & Multidisciplinary glossary of semantic terms \\
\citet{devarda2025iconicita} & Iconicity ratings for the Italian affective lexicon \\
\citet{wicke2025red} & Concreteness and specificity in a presidential debate \\
\citet{bolognesi2026metaphor} & Encyclopedia entry on conceptual metaphor \\
\citet{bolognesi_inpress} & Handbook chapter on abstraction through metaphor (in press) \\
\citet{rambelli2025analogyangle} & Workshop proceedings on analogical abstraction (edited volume) \\
\bottomrule
\end{tabular}
\end{table}

\subsection{The task with humans: in the app and on paper}
The app's child-safe, privacy-preserving design (Section~\ref{sec:seeds}) allowed it to enter 84 school classes, and the task was also used in public engagement activities, where it proved an effective way to explain research on language and abstraction to non-specialists. In schools, the same task was also administered in \textit{paper} form. In a longitudinal study, children aged 9--13 built ladders for prompts that differ in concreteness \cite{villani2025cogsci, villani2026applied}. Language-mediated abstraction improved over time, especially in younger children, and the improvement was not explained by age alone. Abstract prompts yielded shorter hierarchies than concrete ones. The paper version offers control and supervision, the app scale and reach. The game data have also been used to study misspelling patterns across sociodemographic groups \cite{loia2026misspelling}. Their manual curation and a qualitative analysis of players' productions are reported in a companion paper \cite{occhipinti_underreview}.

\subsection{Scaling up with AI}
LLMs reduced the need for a crowd of human players to produce large amounts of taxonomic data, but they also opened a new research line, with three directions. First, LLMs can \textit{play} Word Ladders. \citet{puccetti2025wordnet} instructed Llama~3.1 405B to build ladders for 13,518 nouns while impersonating 45 personas varying in age (8 to 70), profession and gender, yielding 608,310 ladders. The model produced well-ordered ladders and, like humans, found concrete nouns easier than abstract ones; age and profession, but not gender, affected how closely its ladders matched WordNet. Using LLMs in this way requires care. A model trained on large amounts of text, including linguistic resources, partly ``knows the answers'', so its unconstrained ladders are a benchmark of lexical knowledge rather than a simulation of a speaker. Asking it to impersonate a given profile, e.g., an eight-year-old child, constrains its vocabulary and choices, and can yield plausible data on how different speakers might generalize and specify. Whether such simulated data match real speakers is exactly what human ladders make it possible to test. A related study calls for caution: persona prompting had a limited effect on the level of abstraction of short LLM-generated texts, and it raised concerns about the propagation of stereotypes \cite{sommerauer2025simulating}. Second, LLMs can produce specificity \textit{judgements}: quantized local models and GPT-4 approximate human ratings to different degrees \cite{ravelli2024yet}, also when prompted with the Best-Worst Scaling procedure used for the human norms \cite{ravelli_underreview}. Third, language models, and in particular encoders, were tested to automate the validation of human ladders \cite{puccetti_underreview}; so far, they have not proved reliable enough to replace manual curation. Other studies by our group compare humans and LLMs on subordinate categories \cite{pedrotti2025humans}, quantified generalizations \cite{collacciani2024quantifying}, noun compounds \cite{rambelli2024compounds}, and abstractness and inclusiveness in context \cite{puccetti2024abricot} (see also \cite{ilievski2025aligning}). An earlier study examined how masked language models interpret generics and quantifiers \cite{collacciani2023interpretation}. Across these studies, human production data such as word ladders remain the reference against which machine categorization is measured.

\subsection{From ladders to specificity}
Within this network, the game data serve as an \textit{exploratory} complement to the rating norms. Ratings provide stable measures for selected words. Ladders provide production data from real speakers, including children: which categories they retrieve, how far up and down the hierarchy they go, and how this varies across speakers. The curated ladders will feed production-based specificity measures \cite{occhipinti_inprep}. These will be correlated with the human and LLM-generated Best-Worst Scaling ratings, with WordNet depth and with LLM-generated ladders (Section~\ref{sec:curation}).

\section{Lessons Learned for Gamified Research in 2026}
\label{sec:discussion}
Gamification is often presented as a way to reach beyond the usual pool of university students and to involve more diverse sections of the population. Word Ladders did reach children, teenagers, teachers and adults with very different levels of education and dozens of native languages. Precisely for this reason, its deployment offers lessons for researchers who use gamification in 2026 and hope to involve diverse populations.

\paragraph{The crowd is no longer the only route to scale.} Gamification in research has often been justified by the need for many human contributors. Since 2022, many data-generation tasks can be performed by LLMs at a fraction of the cost, as our own studies with LLM players and raters show \cite{puccetti2025wordnet, ravelli2024yet}. What a game can still offer is what AI cannot: data on how real people, in their variety, actually behave, including their errors, their idiosyncrasies and their development. Designing gamified studies for this purpose, rather than for sheer volume, changes what should be rewarded and measured.

\paragraph{People use the game in their own way.} Despite the classic game elements, many people played only a few games, engaged mostly with the first levels and the shared entry prompts, preferred playing alone to the social modes, submitted empty ladders in some 12\% of matches, and arrived in waves tied to school campaigns. Their spelling varies systematically across sociodemographic groups \cite{loia2026misspelling}, and the rules of the game, including the semantic relation it asks for, are not always followed \cite{occhipinti_underreview}. Rules and instructions are not self-enforcing: a gamified study should be designed for the behaviour that players actually show, not for the behaviour that the rules prescribe.

\paragraph{Sociodemographic self-reports are fragile.} The promise of reaching diverse populations is only as good as the information about who those people are, and in our data that information is partly unreliable. In the survey, 428 players (11.6\%) chose the first option of both the education list (\textit{Primary school diploma}) and the profession list (\textit{Actor}), and 329 of them (8.9\%) also chose the first option of the reading-habits question. Forty-five players declared native languages that are highly implausible for this population and that sit at the top of the alphabetical ISO list, such as Abkhazian (20) and Afar (3). Even the date of birth, required at registration, shows the same pattern: 124 accounts (2.8\%) report a date of birth about a century before registration, mostly 1 January 1924, apparently the default value of the date selector. Some 9.7\% of survey respondents did not declare a native language at all, and 48\% chose ``Other'' as their profession. Even the option \textit{Student} was chosen by only 17 players, although many players were pupils. All this suggests that many players skipped through the survey or answered at random, and that the lists, designed for adults, did not fit children. These data therefore require screening before use. This does not rule out group-level analyses \cite{loia2026misspelling}, but it calls for systematic checks on individual profiles. We are currently working on criteria for identifying unreliable profiles, for instance default-answer patterns and inconsistencies between answers, before using sociodemographic variables in any analysis. For future designs we recommend no pre-selected options, age-appropriate questions, an explicit ``prefer not to say'' option, a short explanation of why the information matters, and simple consistency checks. Incentives, such as our peer-filtered leaderboard, reward \textit{completing} a survey, not answering it truthfully.

\paragraph{Ethics shapes the data, so plan for it.} A child-safe lexicon opened the doors of schools, and minimal personal data protected players. In return, sociodemographic information cannot be verified, and the pool of seed words had to be reduced considerably to make it suitable for minors. Such trade-offs are well worth making, and they are best anticipated in the research questions from the start.

\paragraph{Keep game feedback and research data apart.} Players need immediate, motivating and fair feedback; researchers need stable, interpretable data. In Word Ladders the score adapts as the reference graph grows (Section~\ref{sec:scoring}), so the same ladder can receive different scores at different times. This is fair to players, who are not penalized for what the system does not yet know, but it means that in-game scores cannot be compared over time. Logging the state of the game at each play (e.g., the number of previous plays of the prompt and whether an example ladder was shown) is what keeps such data interpretable after the fact.

\paragraph{Crowd validation measures agreement, not correctness.} In Word Ladders a word pair becomes trusted after 20 uses (Section~\ref{sec:scoring}). This extends the expert taxonomy with what speakers know, but it also validates frequent errors and frequent associations that are not IS-A relations, such as \textit{amphibious} above \textit{alligator} or gendered words above professions (Section~\ref{sec:motivation}). Because the entry prompts are played thousands of times, these are exactly the prompts on which popular but invalid pairs reach the threshold first. A trusted arc is evidence of consensus, and it should be treated as such in any downstream resource.

\paragraph{Scoring incentives shape the data.} The adaptive score rewards raw length when little is known about a prompt (Section~\ref{sec:scoring}). Since most prompts beyond the entry levels were played only a few times, advanced players were mostly scored on how many words they wrote, not on whether those words were valid, which may have encouraged long but noisy ladders. Games that collect linguistic data should check what their scoring rewards in the regions of the task where most of the novel data are produced.

\paragraph{Design for provenance.} After the arrival of LLMs, gamified data collection should assume that some players will ask a chatbot for help. We have no direct evidence of this in our data, but supervised sessions, interaction traces such as typing time, and rewards for idiosyncratic but valid answers could mitigate it.

\paragraph{Ecological, but less controlled.} Data collected in the wild are ecologically valid: people play when and where they want, in their own words and without an experimenter. The price is lower reliability, from unverifiable demographics to entries that do not follow the instructions. Gamified collections are therefore best combined with controlled studies, as in the ABSTRACTION research described in Section~\ref{sec:adapt}.

\paragraph{Limitations.} The player sample is dominated by Italian speakers recruited through schools and universities. Players who skipped the survey are not counted in the player figures, the language split of the ladders is estimated, and the quality of the final resource depends on curation work still in progress.

\section{Conclusion}
We have presented Word Ladders, a mobile game for collecting taxonomic word associations, and a deployment of more than three years, now concluding, with more than 4,400 registered players and over 40,000 raw ladders containing more than 38,000 unique word forms. In a laboratory pilot, the gamified task had yielded more data of comparable quality, from more motivated participants, than a conventional survey \cite{genovese_gamification}. In the wild, as the main source of specificity metrics, it proved demanding, mainly because of the manual curation that its data require, and we relied on Best-Worst Scaling for our norms. As a methodological hub, however, the ladder task proved fertile, giving rise to studies with children in schools \cite{villani2025cogsci, villani2026applied}, in public engagement and with AI models \cite{puccetti2025wordnet, ravelli2024yet}. The game engages players in a form of linguistic stretching, but sustaining a strict category-inclusion relation over several steps is cognitively demanding in a playful, unsupervised context, a point developed in a companion paper \cite{occhipinti_underreview}.

For gamified research in 2026, the lessons are that the rules of a linguistic game are not self-enforcing, that people use games in their own way, and that reaching diverse populations is not enough: knowing who they are, and making sure that their answers are their own, must be designed in from the start. Since LLMs can now generate taxonomic chains in seconds, the distinctive contribution of games like Word Ladders is no longer volume, but data on how real people, including children, build categories. The next steps are the completion of the manual curation, the computation of production-based specificity measures \cite{occhipinti_inprep}, and their comparison with the rating norms and with LLM-generated data.

\section*{Acknowledgements}
Funded by the European Union (ERC, ABSTRACTION, 101039777). Views and opinions expressed are however those of the author(s) only and do not necessarily reflect those of the European Union or the European Research Council Executive Agency. Neither the European Union nor the granting authority can be held responsible for them.

\section*{Ethics statement}
The design of the Word Ladders application and the associated data collection received a favourable opinion from the Ethics Committee of the University of Bologna (prot.\ n.\ 0121435, 20 May 2022). Because the project involves minors, an external ethics advisor (Trilateral Research) was appointed at the request of the European Research Council's ethics review, and the development and deployment of the app were discussed with the advisor from the earliest design stages, following the IEEE Standards Association principles for age-appropriate design. The app was developed by a studio certified under ISO 9001 and ISO/IEC 27001, which has no access to the collected data.

Before registering, all users must accept the privacy policy, the terms of use and a participant information sheet on the purpose of the research,\footnote{\url{https://www.abstractionproject.eu/purpose-of-research}, \url{https://www.abstractionproject.eu/terms-conditions}, \url{https://www.abstractionproject.eu/privacy-policy}} which state that participation is voluntary and can be withdrawn at any time. When the date of birth entered at registration is under 18, a pop-up asks a parent or guardian to confirm the registration after reading these documents, and a short video explains them to children in simple terms. In the school sessions, authorizations from parents or legal guardians were collected by the schools; for the longitudinal study in Imola, the activity was part of the school's official educational plan for 2023--2024, participation was voluntary, responses were never graded, and devices without SIM cards, preloaded only with the app, were provided by the University of Bologna to pupils without their own device.

Data collection follows a privacy-by-design approach. Registration requires only an invented username, a password and the date of birth; no names, e-mail addresses or phone numbers are collected, and the app uses no cookies or tracking. Data are encrypted and stored on a dedicated server in the European Union (Paris, France), and researchers access them through a read-only API in which players are identified only by an alphanumeric ID. The data are therefore pseudonymous and are analyzed and disseminated only in aggregated form. Research data are kept until the end of the project (2028). Following the advice of the ethics advisor, the seed words were filtered for content unsuitable for minors (Section~\ref{sec:seeds}) and, to limit the perception of competition, the feedback ``you lost'' at the end of a 1-vs-1 challenge was replaced with ``try again''.
\bibliographystyle{unsrtnat}
\bibliography{references}

@article{von2008designing,
  author    = {von Ahn, Luis and Dabbish, Laura},
  title     = {Designing games with a purpose},
  journal   = {Communications of the ACM},
  volume    = {51},
  number    = {8},
  pages     = {58--67},
  year      = {2008},
  doi       = {10.1145/1378704.1378719}
}

@article{jurgens2014s,
  author    = {Jurgens, David and Navigli, Roberto},
  title     = {It's all fun and games until someone annotates: Video games with a purpose for linguistic annotation},
  journal   = {Transactions of the Association for Computational Linguistics},
  volume    = {2},
  pages     = {449--464},
  year      = {2014},
  doi       = {10.1162/tacl_a_00195}
}

@inproceedings{madge2017testing,
  author    = {Madge, Chris and Kruschwitz, Udo and Chamberlain, Jon and Bartle, Richard and Poesio, Massimo},
  title     = {Testing game mechanics in games with a purpose for {NLP} applications},
  booktitle = {Proceedings of {Games4NLP}: Using Games and Gamification for Natural Language Processing},
  address   = {Valencia, Spain},
  year      = {2017},
  url       = {https://core.ac.uk/download/219803454.pdf}
}

@article{bonetti2021measuring,
  author    = {Bonetti, Federico and Tonelli, Sara},
  title     = {Measuring orthogonal mechanics in linguistic annotation games},
  journal   = {Proceedings of the ACM on Human-Computer Interaction},
  volume    = {5},
  number    = {CHI PLAY},
  pages     = {1--16},
  year      = {2021},
  doi       = {10.1145/3474692}
}

@article{kim2023collecting,
  author    = {Kim, Yoolim and Kogan, Vita V. and Zhang, Cong},
  title     = {Collecting big data through citizen science: Gamification and game-based approaches to data collection in applied linguistics},
  journal   = {Applied Linguistics},
  volume    = {45},
  number    = {1},
  pages     = {198--205},
  year      = {2024},
  doi       = {10.1093/applin/amad039}
}

@article{lumsden2016gamification,
  author    = {Lumsden, Jim and Edwards, Elizabeth A. and Lawrence, Natalia S. and Coyle, David and Munaf{\`o}, Marcus R.},
  title     = {Gamification of cognitive assessment and cognitive training: a systematic review of applications and efficacy},
  journal   = {JMIR Serious Games},
  volume    = {4},
  number    = {2},
  pages     = {e11},
  year      = {2016},
  doi       = {10.2196/games.5888}
}

@article{gundry2019validity,
  author    = {Gundry, David and Deterding, Sebastian},
  title     = {Validity threats in quantitative data collection with games: A narrative survey},
  journal   = {Simulation \& Gaming},
  volume    = {50},
  number    = {3},
  pages     = {302--328},
  year      = {2019},
  doi       = {10.1177/1046878118805515}
}

@article{miller1995wordnet,
  author    = {Miller, George A.},
  title     = {{WordNet}: a lexical database for {English}},
  journal   = {Communications of the ACM},
  volume    = {38},
  number    = {11},
  pages     = {39--41},
  year      = {1995},
  doi       = {10.1145/219717.219748}
}

@article{bolognesi2023specificity,
  author    = {Bolognesi, Marianna Marcella and Caselli, Tommaso},
  title     = {Specificity ratings for {Italian} data},
  journal   = {Behavior Research Methods},
  volume    = {55},
  number    = {7},
  pages     = {3531--3548},
  year      = {2023},
  doi       = {10.3758/s13428-022-01974-6}
}

@article{specificity_en,
  author    = {Ravelli, Andrea Amelio and Bolognesi, Marianna Marcella and Caselli, Tommaso},
  title     = {Specificity ratings for {English} data},
  journal   = {Cognitive Processing},
  volume    = {26},
  number    = {2},
  pages     = {283--302},
  year      = {2025},
  doi       = {10.1007/s10339-024-01239-4}
}

@article{ilievski2025aligning,
  author    = {Ilievski, Filip and Hammer, Barbara and van Harmelen, Frank and Paassen, Benjamin and Saralajew, Sascha and Schmid, Ute and Biehl, Michael and Bolognesi, Marianna and Dong, Xin Luna and Gashteovski, Kiril and Hitzler, Pascal and Marra, Giuseppe and Minervini, Pasquale and Mundt, Martin and {Ngonga Ngomo}, Axel-Cyrille and Oltramari, Alessandro and Pasi, Gabriella and Saribatur, Zeynep G. and Serafini, Luciano and Shawe-Taylor, John and Shwartz, Vered and Skitalinskaya, Gabriella and Stachl, Clemens and van de Ven, Gido M. and Villmann, Thomas},
  title     = {Aligning generalization between humans and machines},
  journal   = {Nature Machine Intelligence},
  volume    = {7},
  number    = {9},
  pages     = {1378--1389},
  year      = {2025},
  doi       = {10.1038/s42256-025-01109-4}
}

@article{genovese_gamification,
  author    = {Genovese, Francesca and Bolognesi, Marianna Marcella and {Di Iorio}, Angelo and Vitali, Fabio},
  title     = {The advantages of gamification for collecting linguistic data: A case study using {Word Ladders}},
  journal   = {Online Journal of Communication and Media Technologies},
  volume    = {14},
  number    = {2},
  pages     = {e202426},
  year      = {2024},
  doi       = {10.30935/ojcmt/14443}
}

@article{wordladders_arxiv,
  author    = {Bolognesi, Marianna Marcella and Collacciani, Claudia and Ferrari, Andrea and Genovese, Francesca and Lamarra, Tommaso and Loia, Adele and Rambelli, Giulia and Ravelli, Andrea Amelio and Villani, Caterina},
  title     = {{Word Ladders}: A mobile application for semantic data collection},
  journal   = {arXiv preprint arXiv:2404.00184},
  year      = {2024},
  doi       = {10.48550/arXiv.2404.00184}
}

@unpublished{occhipinti_underreview,
  author    = {Occhipinti, Laura and Vernillo, Paola and Lamarra, Tommaso and Bolognesi, Marianna Marcella},
  title     = {Language-mediated abstraction and the status of the {IS-A} relation in speakers' mind: insights from a gamified approach},
  note      = {Under review},
  year      = {2026}
}

@inproceedings{villani2025cogsci,
  author    = {Villani, Caterina and Loia, Adele and Bolognesi, Marianna Marcella},
  title     = {Development of linguistic-mediated abstraction: Insights from {Word Ladders} task},
  booktitle = {Proceedings of the 47th Annual Conference of the Cognitive Science Society},
  volume    = {47},
  pages     = {938--946},
  publisher = {Cognitive Science Society},
  year      = {2025},
  url       = {https://escholarship.org/uc/item/0d54k9v9}
}

@article{villani2026applied,
  author    = {Villani, Caterina and Loia, Adele and Bolognesi, Marianna M.},
  title     = {Development of language-mediated abstraction: Insights from word ladders task},
  journal   = {Applied Psycholinguistics},
  volume    = {47},
  pages     = {e48},
  year      = {2026},
  doi       = {10.1017/S0142716426100897}
}

@inproceedings{puccetti2025wordnet,
  author    = {Puccetti, Giovanni and Esuli, Andrea and Bolognesi, Marianna},
  title     = {{Wordnet} and {Word Ladders}: Climbing the abstraction taxonomy with {LLMs}},
  booktitle = {Proceedings of the 13th Global Wordnet Conference},
  pages     = {51--65},
  address   = {Pavia, Italy},
  publisher = {Global Wordnet Association},
  year      = {2025},
  doi       = {10.18653/v1/2025.gwc-1.7}
}

@article{ravelli2024yet,
  author    = {Ravelli, Andrea Amelio and Bolognesi, Marianna Marcella},
  title     = {Yet another approximation of human semantic judgments using {LLMs}... but with quantized local models on novel data},
  journal   = {Italian Journal of Computational Linguistics (IJCoL)},
  volume    = {10},
  number    = {2},
  pages     = {57--78},
  year      = {2024},
  doi       = {10.17454/IJCOL102.04}
}

@unpublished{ravelli_underreview,
  author    = {Ravelli, Andrea Amelio and Bolognesi, Marianna Marcella},
  title     = {Challenges and opportunities of using large language models as informant proxies: A comprehensive study on lexical specificity ratings},
  note      = {Unpublished manuscript},
  year      = {2026}
}

@unpublished{puccetti_underreview,
  author    = {Puccetti, Giovanni and Occhipinti, Laura and Vernillo, Paola and Bolognesi, Marianna Marcella},
  title     = {Automatic validation and cleaning of {Word Ladders} data using {LLMs}},
  note      = {Under review},
  year      = {2026}
}

@misc{chatgpt2022,
  author       = {{OpenAI}},
  title        = {Introducing {ChatGPT}},
  howpublished = {\url{https://openai.com/index/chatgpt/}},
  year         = {2022},
  note         = {Released November 30, 2022}
}

@inproceedings{pedrotti2025humans,
  author    = {Pedrotti, Andrea and Rambelli, Giulia and Villani, Caterina and Bolognesi, Marianna},
  title     = {How humans and {LLMs} organize conceptual knowledge: Exploring subordinate categories in {Italian}},
  booktitle = {Proceedings of the 63rd Annual Meeting of the Association for Computational Linguistics (Volume 1: Long Papers)},
  pages     = {4464--4482},
  address   = {Vienna, Austria},
  publisher = {Association for Computational Linguistics},
  year      = {2025},
  doi       = {10.18653/v1/2025.acl-long.224}
}

@inproceedings{deterding2011game,
  author    = {Deterding, Sebastian and Dixon, Dan and Khaled, Rilla and Nacke, Lennart},
  title     = {From game design elements to gamefulness: defining ``gamification''},
  booktitle = {Proceedings of the 15th International Academic {MindTrek} Conference: Envisioning Future Media Environments},
  pages     = {9--15},
  year      = {2011},
  doi       = {10.1145/2181037.2181040}
}

@article{mcpherson2007gs,
  author    = {McPherson, Jason and Burns, Nicholas R.},
  title     = {{Gs Invaders}: Assessing a computer game-like test of processing speed},
  journal   = {Behavior Research Methods},
  volume    = {39},
  number    = {4},
  pages     = {876--883},
  year      = {2007},
  doi       = {10.3758/BF03192982}
}

@article{deright2015just,
  author    = {DeRight, Jonathan and Jorgensen, Randall S.},
  title     = {{I} just want my research credit: Frequency of suboptimal effort in a non-clinical healthy undergraduate sample},
  journal   = {The Clinical Neuropsychologist},
  volume    = {29},
  number    = {1},
  pages     = {101--117},
  year      = {2015},
  doi       = {10.1080/13854046.2014.989267}
}

@article{long2023games,
  author    = {Long, Bria and Simson, Jan and Bux{\'o}-Lugo, Andr{\'e}s and Watson, Duane G. and Mehr, Samuel A.},
  title     = {How games can make behavioural science better},
  journal   = {Nature},
  volume    = {613},
  number    = {7944},
  pages     = {433--436},
  year      = {2023},
  doi       = {10.1038/d41586-023-00065-6}
}

@incollection{benini2021critical,
  author    = {Benini, Silvia and Thomas, Michael},
  title     = {A critical review of research on gamification and second language acquisition},
  editor    = {Peterson, Mark and Yamazaki, Kasumi and Thomas, Michael},
  booktitle = {Digital Games and Language Learning: Theory, Development and Implementation},
  pages     = {9--46},
  publisher = {Bloomsbury Academic},
  year      = {2021},
  doi       = {10.5040/9781350133037.ch-002}
}

@article{dehghanzadeh2021using,
  author    = {Dehghanzadeh, Hojjat and Fardanesh, Hashem and Hatami, Javad and Talaee, Ebrahim and Noroozi, Omid},
  title     = {Using gamification to support learning {English} as a second language: a systematic review},
  journal   = {Computer Assisted Language Learning},
  volume    = {34},
  number    = {7},
  pages     = {934--957},
  year      = {2021},
  doi       = {10.1080/09588221.2019.1648298}
}

@article{shortt2023gamification,
  author    = {Shortt, Mitchell and Tilak, Shantanu and Kuznetcova, Irina and Martens, Bethany and Akinkuolie, Babatunde},
  title     = {Gamification in mobile-assisted language learning: A systematic review of {Duolingo} literature from public release of 2012 to early 2020},
  journal   = {Computer Assisted Language Learning},
  volume    = {36},
  number    = {3},
  pages     = {517--554},
  year      = {2023},
  doi       = {10.1080/09588221.2021.1933540}
}

@inproceedings{smith2022games,
  author    = {Smith, Annique and Legaki, Nikoletta Zampeta and Hamari, Juho},
  title     = {Games and gamification in flipped classrooms: A systematic review},
  booktitle = {Proceedings of the 6th International {GamiFIN} Conference ({GamiFIN} 2022)},
  series    = {CEUR Workshop Proceedings},
  volume    = {3147},
  pages     = {33--43},
  address   = {Tampere, Finland},
  year      = {2022},
  url       = {https://ceur-ws.org/Vol-3147/paper4.pdf}
}

@article{purgina2020wordbricks,
  author    = {Purgina, Marina and Mozgovoy, Maxim and Blake, John},
  title     = {{WordBricks}: Mobile technology and visual grammar formalism for gamification of natural language grammar acquisition},
  journal   = {Journal of Educational Computing Research},
  volume    = {58},
  number    = {1},
  pages     = {126--159},
  year      = {2020},
  doi       = {10.1177/0735633119833010}
}

@article{eryiugit2023gamified,
  author    = {Eryi{\u{g}}it, G{\"u}l{\c{s}}en and {\c{S}}enta{\c{s}}, Ali and Monti, Johanna},
  title     = {Gamified crowdsourcing for idiom corpora construction},
  journal   = {Natural Language Engineering},
  volume    = {29},
  number    = {4},
  pages     = {909--941},
  year      = {2023},
  doi       = {10.1017/S1351324921000401}
}

@inproceedings{ogawa2020gamification,
  author    = {Ogawa, Haruna and Nishikawa, Hitoshi and Tokunaga, Takenobu and Yokono, Hikaru},
  title     = {Gamification platform for collecting task-oriented dialogue data},
  booktitle = {Proceedings of the Twelfth Language Resources and Evaluation Conference},
  pages     = {7084--7093},
  address   = {Marseille, France},
  publisher = {European Language Resources Association},
  year      = {2020},
  url       = {https://aclanthology.org/2020.lrec-1.876/}
}

@article{smiderle2020impact,
  author    = {Smiderle, Rodrigo and Rigo, Sandro Jos{\'e} and Marques, Leonardo B. and Pe{\c{c}}anha de Miranda Coelho, Jorge Arthur and Jaques, Patricia A.},
  title     = {The impact of gamification on students' learning, engagement and behavior based on their personality traits},
  journal   = {Smart Learning Environments},
  volume    = {7},
  number    = {1},
  pages     = {3},
  year      = {2020},
  doi       = {10.1186/s40561-019-0098-x}
}

@article{hammady2022serious,
  author    = {Hammady, Ramy and Arnab, Sylvester},
  title     = {Serious gaming for behaviour change: a systematic review},
  journal   = {Information},
  volume    = {13},
  number    = {3},
  pages     = {142},
  year      = {2022},
  doi       = {10.3390/info13030142}
}

@article{qian2016game,
  author    = {Qian, Meihua and Clark, Karen R.},
  title     = {Game-based learning and 21st century skills: A review of recent research},
  journal   = {Computers in Human Behavior},
  volume    = {63},
  pages     = {50--58},
  year      = {2016},
  doi       = {10.1016/j.chb.2016.05.023}
}

@article{bolognesi2020abstraction,
  author    = {Bolognesi, Marianna and Burgers, Christian and Caselli, Tommaso},
  title     = {On abstraction: decoupling conceptual concreteness and categorical specificity},
  journal   = {Cognitive Processing},
  volume    = {21},
  number    = {3},
  pages     = {365--381},
  year      = {2020},
  doi       = {10.1007/s10339-020-00965-9}
}

@article{villani2024semantic,
  author    = {Villani, Caterina and Loia, Adele and Bolognesi, Marianna M.},
  title     = {The semantic content of concrete, abstract, specific, and generic concepts},
  journal   = {Language and Cognition},
  volume    = {16},
  number    = {4},
  pages     = {867--894},
  year      = {2024},
  doi       = {10.1017/langcog.2023.64}
}

@article{bolognesi2025beyond,
  author    = {Bolognesi, Marianna},
  title     = {Beyond concreteness: why word specificity is the missing piece in theories on embodied language comprehension},
  journal   = {Frontiers in Psychology},
  volume    = {16},
  pages     = {1718655},
  year      = {2025},
  doi       = {10.3389/fpsyg.2025.1718655}
}

@incollection{villani2026specificity,
  author    = {Villani, Caterina and Bolognesi, Marianna M.},
  title     = {Specificity: Metrics and norms},
  booktitle = {International Encyclopedia of Language and Linguistics (Third Edition)},
  volume    = {12},
  pages     = {678--683},
  publisher = {Elsevier},
  address   = {Amsterdam},
  year      = {2026},
  doi       = {10.1016/B978-0-323-95504-1.00894-2}
}

@inproceedings{rambelli2023contextual,
  author    = {Rambelli, Giulia and Bolognesi, Marianna},
  title     = {Contextual variability depends on categorical specificity rather than conceptual concreteness: A distributional investigation on {Italian} data},
  booktitle = {Proceedings of the 15th International Conference on Computational Semantics (IWCS)},
  pages     = {16--27},
  address   = {Nancy, France},
  publisher = {Association for Computational Linguistics},
  year      = {2023},
  url       = {https://aclanthology.org/2023.iwcs-1.2/}
}

@inproceedings{rambelli2024contextual,
  author    = {Rambelli, Giulia and Bolognesi, Marianna},
  title     = {The contextual variability of {English} nouns: The impact of categorical specificity beyond conceptual concreteness},
  booktitle = {Proceedings of the 2024 Joint International Conference on Computational Linguistics, Language Resources and Evaluation (LREC-COLING 2024)},
  pages     = {15854--15860},
  address   = {Torino, Italia},
  publisher = {ELRA and ICCL},
  year      = {2024},
  doi       = {10.63317/3de8qyegi4wr}
}

@article{lamarra2026specificity,
  author    = {Lamarra, Tommaso and Villani, Caterina and Bolognesi, Marianna Marcella},
  title     = {Specificity effect in concrete/abstract semantic categorization task},
  journal   = {Cognitive Processing},
  volume    = {27},
  number    = {1},
  pages     = {25--43},
  year      = {2026},
  doi       = {10.1007/s10339-025-01286-5}
}

@article{mazzuca2025abstractness,
  author    = {Mazzuca, Claudia and Villani, Caterina and Lamarra, Tommaso and Bolognesi, Marianna Marcella and Borghi, Anna M.},
  title     = {Abstractness impacts conversational dynamics},
  journal   = {Cognition},
  volume    = {258},
  pages     = {106084},
  year      = {2025},
  doi       = {10.1016/j.cognition.2025.106084}
}

@article{occhipinti2026children,
  author    = {Occhipinti, Laura and Villani, Caterina and Lamarra, Tommaso and Loia, Adele and Rambelli, Giulia and Bolognesi, Marianna M.},
  title     = {What makes texts clear and informative for children? {The} role of lexical concreteness and specificity},
  journal   = {Language and Cognition},
  volume    = {18},
  pages     = {e56},
  year      = {2026},
  doi       = {10.1017/langcog.2026.10107}
}

@inproceedings{collacciani2024specifying,
  author    = {Collacciani, Claudia and Ravelli, Andrea Amelio and Bolognesi, Marianna},
  title     = {Specifying genericity through inclusiveness and abstractness continuous scales},
  booktitle = {Proceedings of the 2024 Joint International Conference on Computational Linguistics, Language Resources and Evaluation (LREC-COLING 2024)},
  pages     = {15126--15136},
  address   = {Torino, Italia},
  publisher = {ELRA and ICCL},
  year      = {2024},
  doi       = {10.63317/2wja7ywjx9eh}
}

@inproceedings{puccetti2024abricot,
  author    = {Puccetti, Giovanni and Collacciani, Claudia and Ravelli, Andrea Amelio and Esuli, Andrea and Bolognesi, Marianna},
  title     = {{ABRICOT} - {ABstRactness} and inclusiveness in {COntexT}: A {CALAMITA} challenge},
  booktitle = {Proceedings of the Tenth Italian Conference on Computational Linguistics (CLiC-it 2024)},
  pages     = {1161--1167},
  address   = {Pisa, Italy},
  publisher = {CEUR Workshop Proceedings},
  year      = {2024},
  url       = {https://aclanthology.org/2024.clicit-1.128/}
}

@book{louviere2015best,
  author    = {Louviere, Jordan J. and Flynn, Terry N. and Marley, Anthony A. J.},
  title     = {Best-Worst Scaling: Theory, Methods and Applications},
  publisher = {Cambridge University Press},
  year      = {2015},
  doi       = {10.1017/CBO9781107337855}
}

@article{brysbaert2014concreteness,
  author    = {Brysbaert, Marc and Warriner, Amy Beth and Kuperman, Victor},
  title     = {Concreteness ratings for 40 thousand generally known {English} word lemmas},
  journal   = {Behavior Research Methods},
  volume    = {46},
  number    = {3},
  pages     = {904--911},
  year      = {2014},
  doi       = {10.3758/s13428-013-0403-5}
}

@inproceedings{MultiWordNet_2002,
  author    = {Pianta, Emanuele and Bentivogli, Luisa and Girardi, Christian},
  title     = {{MultiWordNet}: developing an aligned multilingual database},
  booktitle = {Proceedings of the First International Conference on Global {WordNet}},
  address   = {Mysore, India},
  month     = jan,
  year      = {2002},
  url       = {https://hdl.handle.net/11582/499}
}

@misc{ofcom2021offensive,
  author       = {{Ipsos MORI}},
  title        = {Public attitudes towards offensive language on {TV} and radio: Quick reference guide},
  howpublished = {Report commissioned by Ofcom},
  year         = {2021},
  url          = {https://www.ofcom.org.uk/siteassets/resources/documents/research-and-data/tv-radio-and-on-demand-research/tv-research/offensive-language-quick-reference-guide.pdf}
}

@article{rosch1976basic,
  author    = {Rosch, Eleanor and Mervis, Carolyn B. and Gray, Wayne D. and Johnson, David M. and Boyes-Braem, Penny},
  title     = {Basic objects in natural categories},
  journal   = {Cognitive Psychology},
  volume    = {8},
  number    = {3},
  pages     = {382--439},
  year      = {1976},
  doi       = {10.1016/0010-0285(76)90013-X}
}

@unpublished{occhipinti_inprep,
  author    = {Occhipinti, Laura and Vernillo, Paola and Lamarra, Tommaso and Bolognesi, Marianna Marcella},
  title     = {Specificity norms in a production task},
  note      = {Manuscript in preparation},
  year      = {2026}
}

@unpublished{lamarra_underreview,
  author    = {Lamarra, Tommaso and Villani, Caterina and Mazzuca, Claudia and Borghi, Anna M. and Bolognesi, Marianna Marcella},
  title     = {How does sentence specificity shape uncertainty and curiosity in conversational dynamics?},
  note      = {Under review},
  year      = {2026}
}

@article{loia2026misspelling,
  author    = {Loia, Adele and Sperduti, Gianluca and Bolognesi, Marianna Marcella},
  title     = {Evaluating misspelling patterns in gamified data: a sociodemographic analysis for linguistic research},
  journal   = {Text \& Talk},
  volume    = {46},
  number    = {6},
  pages     = {733--759},
  year      = {2026},
  doi       = {10.1515/text-2025-0120}
}

@inproceedings{collacciani2024quantifying,
  author    = {Collacciani, Claudia and Rambelli, Giulia and Bolognesi, Marianna},
  title     = {Quantifying generalizations: Exploring the divide between human and {LLMs}' sensitivity to quantification},
  booktitle = {Proceedings of the 62nd Annual Meeting of the Association for Computational Linguistics (Volume 1: Long Papers)},
  pages     = {11811--11822},
  address   = {Bangkok, Thailand},
  publisher = {Association for Computational Linguistics},
  year      = {2024},
  doi       = {10.18653/v1/2024.acl-long.636}
}

@inproceedings{rambelli2024compounds,
  author    = {Rambelli, Giulia and Chersoni, Emmanuele and Collacciani, Claudia and Bolognesi, Marianna},
  title     = {Can large language models interpret noun-noun compounds? {A} linguistically-motivated study on lexicalized and novel compounds},
  booktitle = {Proceedings of the 62nd Annual Meeting of the Association for Computational Linguistics (Volume 1: Long Papers)},
  pages     = {11823--11835},
  address   = {Bangkok, Thailand},
  publisher = {Association for Computational Linguistics},
  year      = {2024},
  doi       = {10.18653/v1/2024.acl-long.637}
}

@inproceedings{lafourcade2007making,
  author    = {Lafourcade, Mathieu},
  title     = {Making people play for {Lexical Acquisition} with the {JeuxDeMots} prototype},
  booktitle = {SNLP'07: 7th International Symposium on Natural Language Processing},
  address   = {Pattaya, Chonburi, Thailand},
  month     = dec,
  year      = {2007},
  url       = {https://hal-lirmm.ccsd.cnrs.fr/lirmm-00200883}
}

@article{dedeyne2019small,
  author    = {{De Deyne}, Simon and Navarro, Danielle J. and Perfors, Amy and Brysbaert, Marc and Storms, Gert},
  title     = {The ``{Small World of Words}'' {English} word association norms for over 12,000 cue words},
  journal   = {Behavior Research Methods},
  volume    = {51},
  number    = {3},
  pages     = {987--1006},
  year      = {2019},
  doi       = {10.3758/s13428-018-1115-7}
}

@article{bolognesi2026abstraction,
  author    = {Bolognesi, Marianna},
  title     = {Abstraction, embodiment and cognitive delegation to language models},
  journal   = {Frontiers in Psychology},
  volume    = {17},
  pages     = {2038980},
  year      = {2026},
  doi       = {10.3389/fpsyg.2026.2038980}
}

@inproceedings{sommerauer2025simulating,
  author    = {Sommerauer, Pia and Rambelli, Giulia and Caselli, Tommaso},
  title     = {Simulating identity, propagating bias: Abstraction and stereotypes in {LLM}-generated text},
  booktitle = {Findings of the Association for Computational Linguistics: EMNLP 2025},
  pages     = {19812--19831},
  address   = {Suzhou, China},
  publisher = {Association for Computational Linguistics},
  year      = {2025},
  doi       = {10.18653/v1/2025.findings-emnlp.1080}
}

@inproceedings{collacciani2023interpretation,
  author    = {Collacciani, Claudia and Rambelli, Giulia},
  title     = {Interpretation of generalization in masked language models: An investigation straddling quantifiers and generics},
  booktitle = {Proceedings of the Ninth Italian Conference on Computational Linguistics (CLiC-it 2023)},
  pages     = {143--153},
  address   = {Venice, Italy},
  publisher = {CEUR Workshop Proceedings},
  year      = {2023},
  url       = {https://aclanthology.org/2023.clicit-1.19/}
}

@inproceedings{mazzuca2024abstract,
  author    = {Mazzuca, Claudia and Villani, Caterina and Lamarra, Tommaso and Bolognesi, Marianna Marcella and Borghi, Anna M.},
  title     = {Abstract sentences elicit more uncertainty and curiosity than concrete sentences},
  booktitle = {Proceedings of the 46th Annual Conference of the Cognitive Science Society},
  volume    = {46},
  pages     = {1425--1432},
  publisher = {Cognitive Science Society},
  year      = {2024},
  url       = {https://escholarship.org/uc/item/7cj2g289}
}

@inproceedings{lamarra2025concrete,
  author    = {Lamarra, Tommaso and Ravelli, Andrea Amelio and Bolognesi, Marianna and Vigliocco, Gabriella},
  title     = {Be concrete and specific: how speakers introduce novel topics in naturalistic language},
  booktitle = {Proceedings of the 47th Annual Conference of the Cognitive Science Society},
  volume    = {47},
  pages     = {6591},
  publisher = {Cognitive Science Society},
  year      = {2025},
  url       = {https://escholarship.org/uc/item/9r16h9gt}
}

@inproceedings{occhipinti2026cogsci,
  author    = {Occhipinti, Laura and Villani, Caterina and Lamarra, Tommaso and Loia, Adele and Rambelli, Giulia and Bolognesi, Marianna M.},
  title     = {Cognitive efficiency and perceived text quality in children: how concreteness and specificity shape clarity and informativeness},
  booktitle = {Proceedings of the 48th Annual Conference of the Cognitive Science Society},
  volume    = {48},
  pages     = {3433--3440},
  publisher = {Cognitive Science Society},
  year      = {2026},
  url       = {https://escholarship.org/uc/item/00j004t8}
}

@article{banks2023consensus,
  author    = {Banks, Briony and Borghi, Anna M. and Fargier, Rapha{\"e}l and Fini, Chiara and Jonauskaite, Domicele and Mazzuca, Claudia and Montalti, Martina and Villani, Caterina and Woodin, Greg},
  title     = {Consensus paper: Current perspectives on abstract concepts and future research directions},
  journal   = {Journal of Cognition},
  volume    = {6},
  number    = {1},
  pages     = {62},
  year      = {2023},
  doi       = {10.5334/joc.238}
}

@article{reilly2025semantic,
  author    = {Reilly, Jamie and Shain, Cory and Borghesani, Valentina and Kuhnke, Philipp and Vigliocco, Gabriella and Peelle, Jonathan E. and Mahon, Bradford Z. and Buxbaum, Laurel J. and Majid, Asifa and Brysbaert, Marc and Borghi, Anna M. and {De Deyne}, Simon and Dove, Guy and Papeo, Liuba and Pexman, Penny M. and Poeppel, David and Lupyan, Gary and Boggio, Paulo and Hickok, Gregory and Gwilliams, Laura and Fernandino, Leonardo and Mirman, Daniel and Chrysikou, Evangelia G. and Sandberg, Chaleece W. and Crutch, Sebastian J. and Pylkk{\"a}nen, Liina and Yee, Eiling and Jackson, Rebecca L. and Rodd, Jennifer M. and Bedny, Marina and Connell, Louise and Kiefer, Markus and Kemmerer, David and de Zubicaray, Greig and Jefferies, Elizabeth and Lynott, Dermot and Siew, Cynthia S. Q. and Desai, Rutvik H. and McRae, Ken and Diaz, Michele T. and Bolognesi, Marianna and Fedorenko, Evelina and Kiran, Swathi and Montefinese, Maria and Binder, Jeffrey R. and Yap, Melvin J. and Hartwigsen, Gesa and Cantlon, Jessica and Bi, Yanchao and Hoffman, Paul and Garcea, Frank E. and Vinson, David},
  title     = {What we mean when we say semantic: Toward a multidisciplinary semantic glossary},
  journal   = {Psychonomic Bulletin \& Review},
  volume    = {32},
  number    = {1},
  pages     = {243--280},
  year      = {2025},
  doi       = {10.3758/s13423-024-02556-7}
}

@article{devarda2025iconicita,
  author    = {de Varda, Andrea Gregor and Lamarra, Tommaso and Ravelli, Andrea Amelio and Saponaro, Chiara and Giustolisi, Beatrice and Bolognesi, Marianna},
  title     = {{IconicITA}: Iconicity ratings of the {Italian} affective lexicon},
  journal   = {PLOS ONE},
  volume    = {20},
  number    = {12},
  pages     = {e0337947},
  year      = {2025},
  doi       = {10.1371/journal.pone.0337947}
}

@article{wicke2025red,
  author    = {Wicke, Philipp and Bolognesi, Marianna M.},
  title     = {Red and blue language: Word choices in the {Trump} and {Harris} 2024 presidential debate},
  journal   = {PLOS ONE},
  volume    = {20},
  number    = {6},
  pages     = {e0324715},
  year      = {2025},
  doi       = {10.1371/journal.pone.0324715}
}

@incollection{bolognesi2026metaphor,
  author    = {Bolognesi, Marianna M.},
  title     = {Conceptual metaphor},
  booktitle = {International Encyclopedia of Language and Linguistics (Third Edition)},
  volume    = {4},
  pages     = {526--529},
  publisher = {Elsevier},
  address   = {Amsterdam},
  year      = {2026},
  doi       = {10.1016/B978-0-323-95504-1.01390-9}
}

@incollection{bolognesi_inpress,
  author    = {Bolognesi, Marianna and Vernillo, Paola},
  title     = {Abstraction through metaphor: Theoretical and empirical perspectives},
  booktitle = {Handbook of Language and Cognition},
  editor    = {Speed, Laura and Hartmann, Stefan},
  publisher = {Bloomsbury},
  address   = {London},
  year      = {in press}
}

@proceedings{rambelli2025analogyangle,
  editor    = {Rambelli, Giulia and Ilievski, Filip and Bolognesi, Marianna and Sommerauer, Pia},
  title     = {Proceedings of the 2nd Workshop on Analogical Abstraction in Cognition, Perception, and Language ({Analogy-Angle II})},
  address   = {Vienna, Austria},
  publisher = {Association for Computational Linguistics},
  year      = {2025},
  doi       = {10.18653/v1/2025.analogyangle-1}
}
\end{document}